\documentclass{article}
\usepackage{iftex}
\ifPDFTeX
  \pdfoutput=1
\fi
\PassOptionsToPackage{table}{xcolor}
\usepackage{colm2024_conference}
\usepackage{amsmath,amssymb,mathtools}
\usepackage{graphicx,booktabs,multirow,tabularx,colortbl}
\usepackage{marvosym,enumitem,xspace,xurl}
\usepackage{caption,float}
\usepackage[capitalize,noabbrev]{cleveref}

\newcommand{\benchname}{\textbf{\textsc{CADFlow}}\xspace}
\newcommand{\eg}{\textit{e.g.}\xspace}

\definecolor{linkskyblue}{HTML}{3AA0D8}
\hypersetup{allcolors=linkskyblue}
\definecolor{cadInk}{HTML}{293E48}
\definecolor{cadRule}{HTML}{52626A}
\definecolor{cadHeader}{HTML}{EDF2F7}
\definecolor{cadRow}{HTML}{EDF2F7}
\definecolor{cadOverallFill}{HTML}{BDDCD5}
\definecolor{cadTokenFill}{HTML}{D7D2E8}
\definecolor{cadGain}{HTML}{32CB00}
\definecolor{cadLoss}{HTML}{FF0000}
\renewcommand{\bibfont}{\small\raggedright\urlstyle{same}}
\DeclareFontShape{T1}{cmtt}{b}{n}{<->ssub*cmtt/m/n}{}
\newcommand{\cadTableSetup}{%
  \small\centering\arrayrulecolor{black}%
  \setlength{\tabcolsep}{5pt}%
  \renewcommand{\arraystretch}{1.25}%
}
\AddToHook{env/table/after}{\arrayrulecolor{black}}
\newcommand{\cadmodel}[2]{%
  \makebox[11pt][c]{\raisebox{-1.35pt}{\includegraphics[width=8pt,height=8pt,keepaspectratio]{figures/model_logos/#1.pdf}}}%
  \hspace{3pt}{#2}}
\newcommand{\cadbar}[3]{%
  \begin{tikzpicture}[baseline=0pt,x=1pt,y=1pt]
    \path[use as bounding box] (0,-3.2) rectangle (46,9.2);
    \fill[#1,rounded corners=1.1pt] (0,-2.6) rectangle ({46*#2},8.6);
    \node[anchor=base,inner sep=0pt] at (23,0) {#3};
  \end{tikzpicture}%
}

\title{\texorpdfstring{%
  \raisebox{-0.82em}{\includegraphics[height=2.45em]{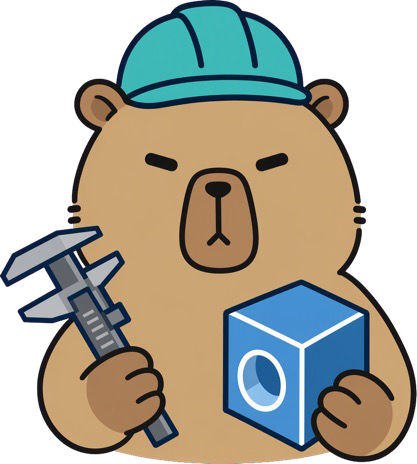}}\hspace{0.55em}%
  \parbox[c]{0.785\textwidth}{\centering CADFlow: Evaluating Multimodal Agents on\\
    Productivity Tasks via Professional CAD Workflows}%
}{CADFlow: Evaluating Multimodal Agents on Productivity Tasks via Professional CAD Workflows}}
\newcommand{\cadProjectURL}{https://cadflowbench.github.io/}
\newcommand{\cadLinkIcon}[2][0 0 0 0]{%
  \raisebox{\dimexpr.33em-.5\height\relax}{\includegraphics[trim=#1,height=.96em]{figures/link_icons/#2.pdf}}%
  \hspace{.34em}}
\DeclareRobustCommand{\cadGlobe}{\cadLinkIcon{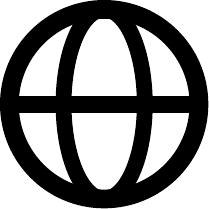}}
\DeclareRobustCommand{\cadCodeIcon}{\cadLinkIcon[0 .205 0 .297]{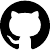}}
\DeclareRobustCommand{\cadBenchmarkIcon}{\cadLinkIcon[0 .295 0 .395]{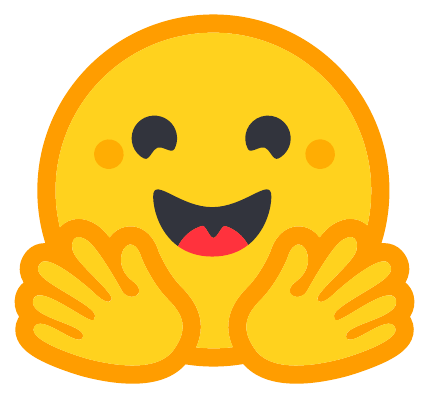}}
\newcommand{\cadProjectLabel}{\textcolor{linkskyblue}{\cadGlobe\textbf{Project Page}}}
\DeclareRobustCommand{\cadProjectLink}{%
  \ifx\cadProjectURL\empty
    \cadProjectLabel
  \else
    \href{\cadProjectURL}{\cadProjectLabel}%
  \fi}

\author{%
  {\normalsize\bfseries
  \begin{tabular}{@{}c@{}}
    Yuchi Wang\textsuperscript{1,2\thinspace*\textdaggerdbl}\hspace{0.76em}%
    Xinyu Fang\textsuperscript{2,3\thinspace*}\hspace{0.76em}%
    Rongyao Fang\textsuperscript{2\thinspace*}\hspace{0.76em}%
    Tiancheng Gu\textsuperscript{2,4}\hspace{0.76em}%
    Weihao Yu\textsuperscript{2,5}\\[0.35em]
    Xilin Wei\textsuperscript{2,6}\hspace{0.76em}%
    Yizhou Wang\textsuperscript{1,2}\hspace{0.76em}%
    Dayiheng Liu\textsuperscript{2}\hspace{0.76em}%
    Hongsheng Li\textsuperscript{1\thinspace\textdagger}\hspace{0.76em}%
    Shuai Bai\textsuperscript{2\thinspace\textdagger}
  \end{tabular}}\\[0.65em]
  {\small\normalfont
  \begin{tabular}{@{}c@{}}
    \textsuperscript{1}MMLab, CUHK\quad
    \textsuperscript{2}Alibaba Token Foundry\quad
    \textsuperscript{3}Zhejiang University\\
    \textsuperscript{4}University of Sydney\quad
    \textsuperscript{5}Chinese University of Hong Kong\quad
    \textsuperscript{6}Fudan University
  \end{tabular}}\\[0.4em]
  {\small\normalfont\Letter\enspace
    \texttt{wangyuchi@link.cuhk.edu.hk,\ hsli@ee.cuhk.edu.hk,\ baishuai.bs@alibaba-inc.com}}\\[0.75em]
  {\small\normalfont\cadProjectLink
  \qquad\href{https://github.com/wangyuchi369/CADFlow_Bench}{\textcolor{linkskyblue}{\cadCodeIcon\textbf{Code}}}%
  \qquad\href{https://huggingface.co/datasets/YuchiWang/CADFlow_Bench}{\textcolor{linkskyblue}{\cadBenchmarkIcon\textbf{Benchmark}}}}}

\newcommand{\cadAuthorNote}{%
  \begingroup
  \renewcommand{\thefootnote}{}%
  \begin{NoHyper}\footnotetext{%
    \mbox{\textsuperscript{*}\,Equal contribution.\hspace{.85em}%
      \textsuperscript{\textdagger}\,Corresponding authors.\hspace{.85em}%
      \textsuperscript{\textdaggerdbl}\,Work done during an internship at Alibaba Token Foundry.}}%
  \end{NoHyper}%
  \endgroup}

\hypersetup{
  pdftitle={CADFlow: Evaluating Multimodal Agents on Productivity Tasks via Professional CAD Workflows},
  pdfauthor={Yuchi Wang, Xinyu Fang, Rongyao Fang, Tiancheng Gu, Weihao Yu, Xilin Wei, Yizhou Wang, Dayiheng Liu, Hongsheng Li, Shuai Bai}
}

\begin{document}
\vspace*{\dimexpr-\topskip-6pt\relax}
\maketitle
\cadAuthorNote
\vspace{-0.75em}
\begin{minipage}{\linewidth}
    \centering
    \includegraphics[width=\linewidth]{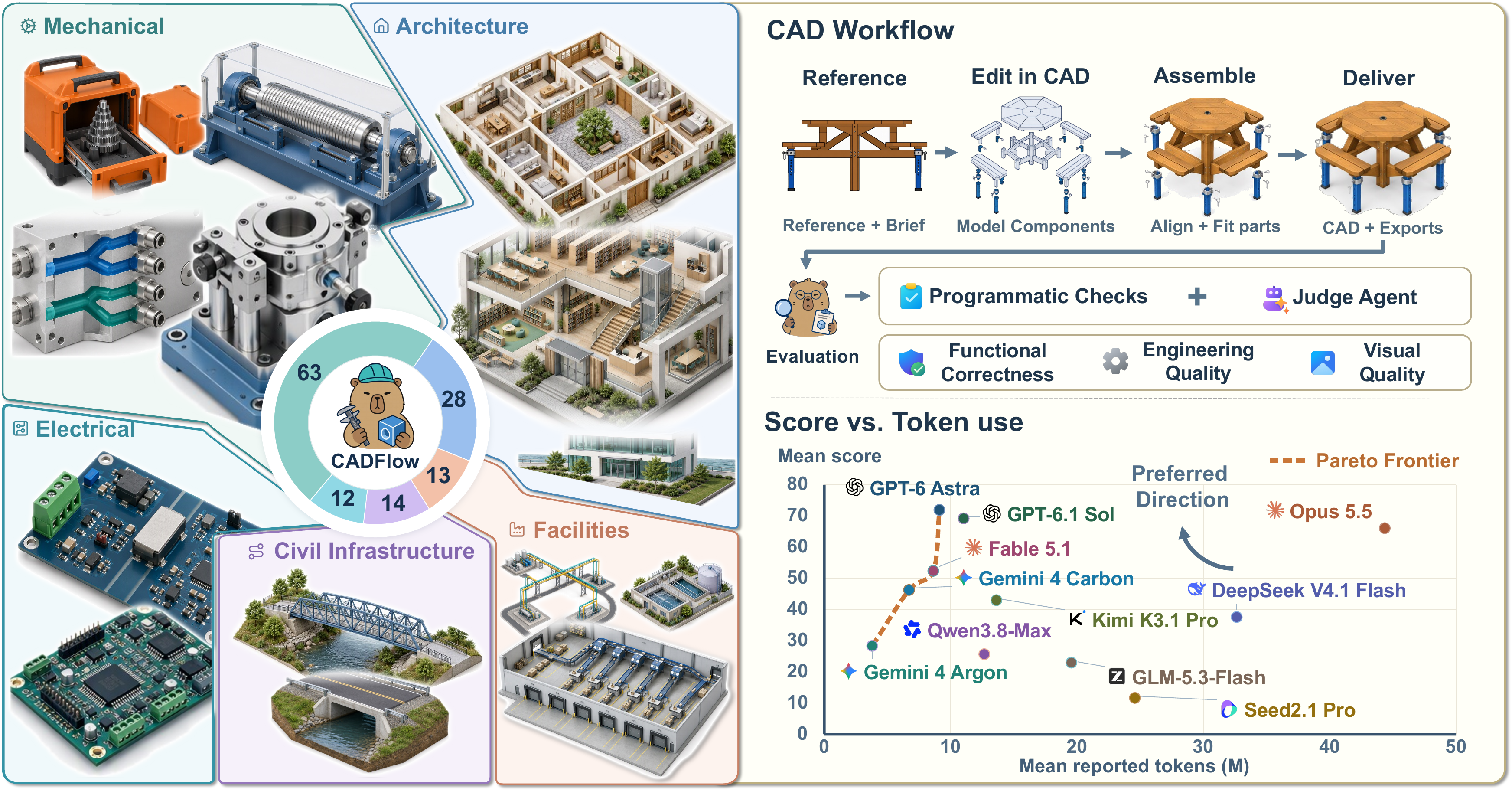}
    \captionof{figure}{\textbf{Overview of \benchname{}.} \textbf{Left:} \benchname{} comprises 130 professional CAD assignments spanning five broad real-world application domains. \textbf{Top right:} Each assignment requires completing a multi-stage CAD workflow rather than a single operation, after which programmatic checks and an independent judge agent assess functional correctness, engineering quality, and visual quality. \textbf{Bottom right:} Mean score versus reported token usage across eleven frontier (M)LLMs reveals varied trade-offs between performance and token consumption, alongside substantial headroom for current multimodal agents.}
    \label{fig:overview}
  \end{minipage}\par

\vspace{0.4em}
\begingroup
\setlength{\parskip}{2pt}
\setlength{\topsep}{1pt}
\setlength{\leftmargini}{2em}
\begin{abstract}

Multimodal large language models are increasingly deployed as agents for professional work, making it essential to evaluate whether advances in their capabilities translate into reliable completion of workflows traditionally carried out by human experts. We study this question through computer-aided design (CAD), a representative productivity domain that demands visual-spatial reasoning and long-horizon tool use while providing explicit constraints for reliable evaluation. However, existing CAD benchmarks largely focus on simple parts and isolated operations, leaving complete professional workflows underexplored. We therefore introduce \benchname, a benchmark of 130 professional CAD assignments spanning five domains, from mechanical design and architecture to circuit and PCB design. Each assignment pairs a detailed engineering brief with heterogeneous materials, such as drawings, specifications, and existing native CAD projects, requiring agents to coordinate interdependent operations in native CAD environments to deliver a coherent design. To evaluate these open-ended deliverables, we combine programmatic checks of explicit constraints with independent agent inspection, scoring functional correctness, engineering quality, and visual quality separately. Experiments across twelve frontier (M)LLMs show that even the strongest agent reaches only 71.93 out of 100, and most score below 50. While current models can often construct plausible basic geometry, they struggle to maintain coherence across long-horizon workflows and satisfy professional assembly and manufacturing requirements.

\end{abstract}

\endgroup
\clearpage
\begingroup\setlength{\parskip}{3pt}
\section{Introduction}
\label{sec:intro}

Multimodal large language models are rapidly evolving from conversational assistants into agents that undertake professional work~\citep{openai2026gpt6astra,anthropic2026fable52,qwen38,deepseek2026v41flash}. Advances in coding and computer use have extended their reach to diverse areas such as data analysis~\citep{hong2025data}, presentation creation~\citep{zheng2025pptagent}, and 3D modeling~\citep{fang2026blenderworld,lin2026frontier3dbench}. As expectations grow that these agents will substantially boost productivity, it becomes critical to evaluate \textbf{whether advances in model capabilities translate into reliable completion of professional workflows} traditionally performed by humans. In this context, we select computer-aided design (CAD)~\citep{bi2020computer}, a representative professional domain underpinning modern industry, as a suitable testbed. On the one hand, completing a CAD assignment requires agents to interpret specialized requirements, sustain coding over long horizons, and integrate visual inspection with 3D spatial reasoning, reflecting the demands of many professional workflows. On the other hand, compared with tasks that rely more heavily on subjective judgment, CAD tasks provide explicit dimensional requirements and assembly constraints that support reliable evaluation.

Indeed, several benchmarks already evaluate models on CAD tasks. Early work, such as Text2CAD~\citep{khan2409text2cad} and DeepCAD~\citep{wu2021deepcad}, framed CAD modeling as structured construction-sequence prediction, while more recent efforts, exemplified by BenchCAD~\citep{zhang2026benchcad,benchcad2_2026}, evaluate agentic generation through code execution and tool use. However, we argue that existing evaluations still fall short of real-world practice in three respects.
\textbf{(1) Narrow domain coverage.} Most benchmarks focus on modeling small industrial parts, pairing short queries with relatively simple components~\citep{zhang2026benchcad,khan2409text2cad}. In contrast, real design assignments often span broader application contexts, such as architecture and electrical design, and involve substantially more complex and specialized requirements.
\textbf{(2) Isolated operations.} Most emphasize modeling from scratch~\citep{doris2026cadbench,wang2026text2cad}, while editing and assembly, even when included, are still evaluated as standalone tasks~\citep{zhang2026benchcad,perrett2026neuralcad,dong2026muse}. Professional CAD practice instead requires completing systematic engineering projects with interdependent steps, integrating these operations into multi-stage workflows.
\textbf{(3) Limited interfaces.} Most benchmarks rely either on CadQuery~\citep{CadQuery,wang2026text2cad}, which focuses on geometry construction rather than native CAD projects, or on GUI interaction via screenshots and mouse actions~\citep{dong2026cadworld}, which entangles CAD capability with graphical manipulation and aligns less well with modern agent workflows centered on direct CAD access through code execution and MCP-based tool calling.

To address these limitations and establish CAD as a faithful testbed for professional productivity, we propose \benchname, a benchmark comprising 130 CAD assignments with complex workflows across five application domains (Figure~\ref{fig:overview}). Assignments pair varied instruction formats with heterogeneous inputs, including drawings, specifications, and existing native CAD projects. Working in FreeCAD~\citep{FreeCAD} or KiCad~\citep{KiCad} via MCP tools and code execution, agents must interpret requirements and coordinate operations such as creation, editing, and assembly to deliver native CAD projects.
Building such a benchmark requires broad compositional coverage and causal workflow coherence. To avoid diversity collapse, we sample valid configurations from a design matrix across domain, language, format, operations, and inputs. We then develop engineering briefs around a core design intervention so that upstream decisions constrain downstream work, with domain experts revising each brief to verify cross-stage coupling and eliminate shortcuts that could bypass the intended operation chain.
Finally, we pair each assignment with an expert-validated checklist and adopt a dual-track protocol combining programmatic checks with independent agent inspection, separately scoring functional correctness, engineering quality, and visual quality to capture distinct yet complementary aspects of a CAD deliverable.

\looseness=-1 We benchmark twelve frontier (M)LLMs on \benchname and find that professional CAD workflows remain far from solved. Even the strongest model, GPT-6 Astra, achieves an overall score of only 71.93 out of 100, while eight of the twelve evaluated models score below 50. Across models, functional correctness varies much more widely than engineering or visual quality, indicating that current agents can often produce visually plausible structures while still missing critical functional constraints. Fine-grained capability analysis reinforces this gap: models reach an 80.7\% functional-unit pass rate on geometry and layout, yet performance drops markedly on assembly and connections (59.7\%), project files and exports (55.3\%), and manufacturing and maintenance requirements (50.3\%). Our workflow continuation study further shows that supplying an intermediate native project improves downstream completion, suggesting that current agents struggle to maintain coherence across long-horizon workflows. Finally, validation with ten CAD experts across 100 artifacts shows that our dual-track scores align well with expert holistic judgments (Pearson $r = 0.74$). We hope \benchname will serve as a reliable and challenging testbed and inspire future research on multimodal agents for both professional CAD and broader productivity tasks.

\par\endgroup

\section{Related Works}
\label{sec:rel}

\subsection{Multimodal Agents for Professional Work}

Multimodal agents have recently been extended to diverse professional tasks, such as data analysis and spreadsheet manipulation~\citep{hong2025data,li2023sheetcopilot}, presentation generation~\citep{zheng2025pptagent}, webpage generation~\citep{wei2026codesignbenchmultimodalcollaborative}, and iterative 3D editing~\citep{huang2024blenderalchemy}. Evaluation of such tasks has also advanced rapidly, broadly following two main paradigms.
\textbf{(1) Task execution in integrated environments.} This line of work~\citep{merrill2026terminal,trivedi2024appworld,boisvert2024workarena++,xu2026theagentcompany} emphasizes cross-application operation and tool coordination in a shared environment. For example, OSWorld evaluates task completion in real desktop environments~\citep{xie2024osworld}, with related benchmarks examining MCP-based interaction and workflows across office applications~\citep{jia2026osworld,wang2024officebench}.
\textbf{(2) Professional tasks.} This paradigm focuses on authentic domain demands and typically evaluates agents within specialized software~\citep{phan2025humanity,starace2025paperbench,wei2026codesignbenchmultimodalcollaborative}. It encompasses both broad benchmarks such as GDPval~\citep{patwardhan2026gdpval} and ALE~\citep{sun2026agents}, which assess economically valuable work across diverse professional domains, and domain-focused benchmarks examining specialized outputs, such as BlenderWorld for 3D modeling~\citep{fang2026blenderworld}, RefCraft for webpage construction~\citep{wang2026refcraft}, and SpreadsheetBench for spreadsheet manipulation~\citep{ma2024spreadsheetbench}.
Within this landscape, \benchname uses CAD as a representative testbed for evaluating the ability of agents to complete professional workflows.

\subsection{CAD Generation and Evaluation}

\looseness=-1 CAD has been widely studied as a professional domain for automated design generation and evaluation~\citep{zhang2026agentic,zou2026assessing}. Early work established structured CAD generation through learned construction sequences~\citep{wu2021deepcad,khan2409text2cad} and executable programs~\citep{rukhovich2025cad,kolodiazhnyi2505cadrille,du2024blenderllm}, while more recent approaches use tool-augmented agents to construct and revise designs~\citep{mallis2025cad,hu2026itercad,alrashedy2025generating,lu2026cadforge,yang2026depthbenchcad}. BenchCAD~\citep{zhang2026benchcad} provides a representative benchmark for CadQuery-based~\citep{CadQuery} industrial part modeling, assessing generated designs through geometric similarity metrics. Other benchmarks explore several complementary directions. Some broaden input and task coverage, incorporating diverse modalities and specification styles~\citep{li2026realcadbench,doris2026cadbench,wang2026text2cad}, editing of existing designs~\citep{perrett2026neuralcad}, multi-component assembly~\citep{dong2026muse,zhu2026industrialcad,yang2026p3d}, and broader 3D reconstruction and creation tasks~\citep{liu20263dharnessbench,lin2026frontier3dbench}. Others strengthen evaluation beyond geometric similarity: CADTests~\citep{mallis2026text} verifies textual requirements through executable checks, while HistCAD and CADEngBench~\citep{dong2025histcad,singh2026cadengbench} examine constraint preservation under edits, parametric robustness, and other engineering properties. Recent efforts also investigate multi-stage tasks within native CAD environments. CADWorld~\citep{dong2026cadworld} evaluates long-horizon FreeCAD GUI workflows, while Parametric CAD Bench v3~\citep{chen2026parametric} includes tasks that require creating a design and subsequently editing it. Yet these benchmarks still deviate somewhat from real-world practice. \benchname instead focuses on more realistic professional assignments that combine broader domain coverage with complete workflows.

\begin{figure}[htbp]
    \centering
    \includegraphics[width=\linewidth]{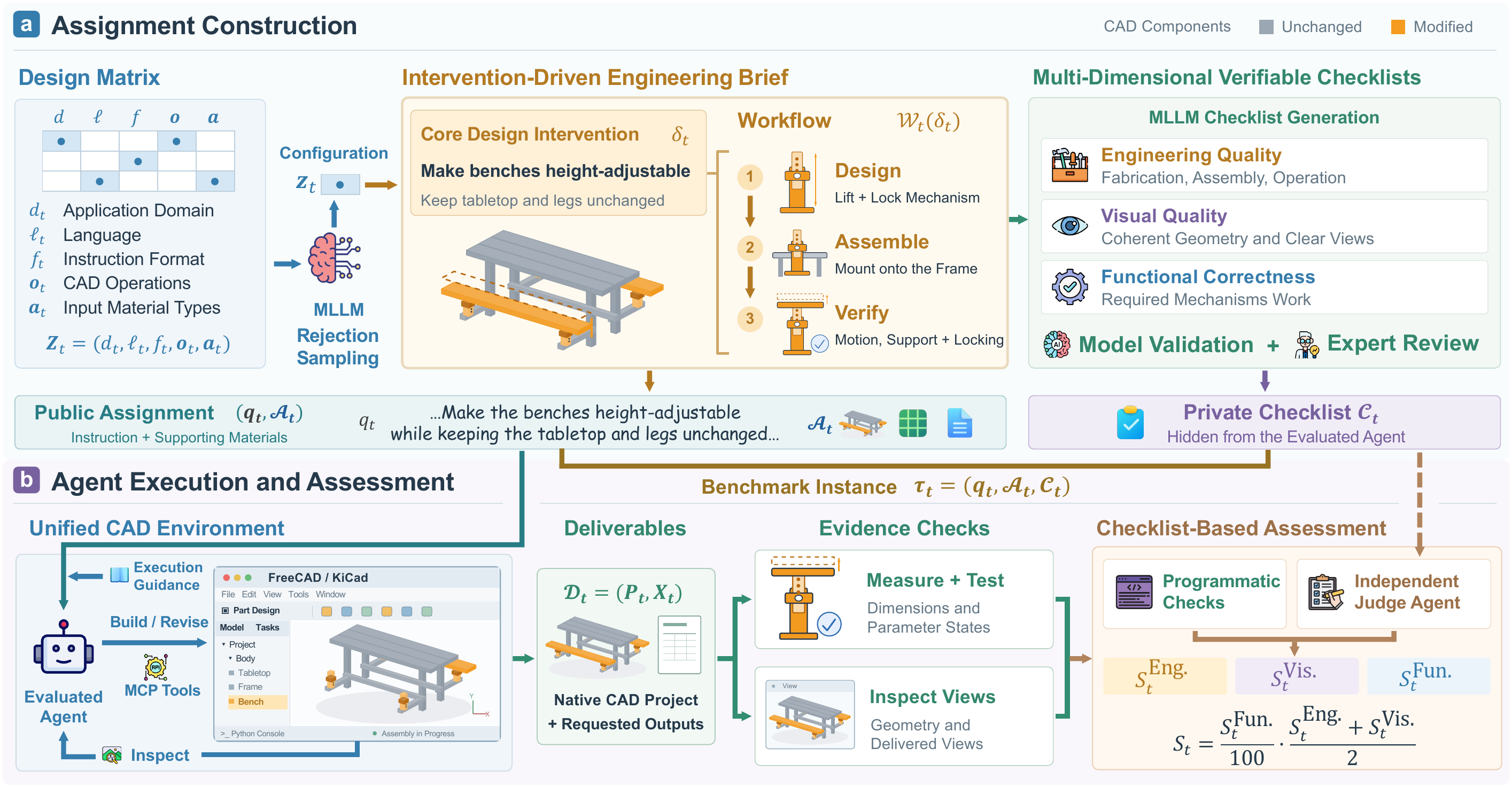}
    \caption{\textbf{Overview of \benchname\ construction and evaluation.}
\textbf{(a) Assignment Construction:} Valid configurations $\mathbf{Z}_t$ sampled from a design matrix are developed around a core intervention $\delta_t$ into coupled workflows, yielding a public assignment $(q_t, \mathcal{A}_t)$ and a validated private checklist $\mathcal{C}_t$ covering functional correctness, engineering quality, and visual quality.
\textbf{(b) Agent Execution and Assessment:} Receiving only $(q_t, \mathcal{A}_t)$, the agent iteratively edits and inspects FreeCAD/KiCad projects via MCP tools and Python to submit $\mathcal{D}_t = (P_t, X_t)$, which programmatic checks and an independent judge agent assess against $\mathcal{C}_t$ using native and visual evidence to produce $S_t$.}
    \label{fig:construct}
\end{figure}

\section{Benchmark Design}
\label{sec:benchmark}

Figure~\ref{fig:construct}(a) illustrates the formulation and curation of \benchname{}. We first formalize each benchmark instance and its required deliverables (\textsection~\ref{sec:task_formulation}), and then describe how compositional configuration sampling and intervention-driven engineering briefs jointly achieve broad coverage and workflow coherence across stages (\textsection~\ref{sec:construction}). Finally, we detail the construction of verifiable checklists (\textsection~\ref{sec:checklist}).

\subsection{Assignment Formulation}
\label{sec:task_formulation}

In \benchname, an \emph{assignment} is a complete engineering commission and constitutes one evaluation instance. Each assignment $t$ pairs a natural-language instruction $q_t$ with a set of supporting materials $\mathcal{A}_t$, such as existing native CAD projects, engineering drawings, data tables, and component libraries. To support fine-grained evaluation, we construct an additional verifiable checklist $\mathcal{C}_t$ from the assignment requirements, defining each benchmark instance as $\tau_t=(q_t,\mathcal{A}_t,\mathcal{C}_t)$. During evaluation, $\mathcal{C}_t$ remains withheld from the agent, which receives only $(q_t,\mathcal{A}_t)$. The agent must interpret these multimodal inputs, execute a coordinated sequence of CAD operations, and produce a deliverable package $\mathcal{D}_t=(P_t,X_t)$, where $P_t$ is a native CAD project and $X_t$ comprises auxiliary requested outputs such as drawings, bills of materials, and technical notes.

\subsection{Broad and Causal Assignment Curation}
\label{sec:construction}

We construct \benchname with two complementary objectives: broad compositional coverage across engineering scenarios and causal coherence within each workflow. We achieve breadth through a design matrix that governs assignment composition and establish coherence through engineering briefs that couple the required operations around a core design intervention, so that upstream decisions constrain downstream work. Finally, an MLLM converts each verified brief into a fluent assignment instruction.

\paragraph{Compositional Configuration Sampling.}
Assignments generated by directly prompting MLLMs often feature repetitive scenarios and homogeneous phrasing. We therefore adopt a reverse-design strategy: we first define a multi-axis design matrix spanning key assignment dimensions, and then draw valid configurations via rejection sampling.
Specifically, we represent each assignment's composition as a configuration $\mathbf{Z}_t=(d_t,\ \ell_t,\ f_t,\ \mathbf{o}_t,\ \mathbf{a}_t)$, specifying the application domain $d_t$, language $\ell_t$, and instruction format $f_t$ (such as a design brief or a handover note). The binary vector $\mathbf{o}_t$ marks required CAD operations, including design creation, design editing, component assembly, parameter adjustment, and manufacturing preparation. Likewise, $\mathbf{a}_t$ marks available input material types, including native CAD projects, engineering drawings and annotated images, technical specifications and data tables, component libraries, and reference documents.
We sample candidate configurations $\mathbf{z}_t$ from this matrix, each specifying a potential assignment. Because arbitrary combinations are not always valid (\eg, design editing requires an existing native CAD project as input), we employ an MLLM judge to reject configurations with conflicting requirements, missing inputs, or implausible engineering setups. The accepted configurations serve as structural blueprints for downstream brief synthesis, expanding assignment diversity while offering flexible control over distributions across dimensions.

\paragraph{Intervention-Driven Engineering Briefs.}
While the design matrix ensures compositional diversity, it alone does not guarantee workflow coherence, as realistic CAD assignments require causally coupled stages rather than a loose collection of isolated operations. To establish such coupling, we ground each accepted configuration in a concrete engineering brief anchored on a core design intervention $\delta_t$, whose resolution unfolds across interdependent operations:
$\mathcal{W}_t(\delta_t): \omega_{t,1} \rightarrow \omega_{t,2} \rightarrow \cdots \rightarrow \omega_{t,K_t},$
where $\mathcal{W}_t$ denotes the workflow for assignment $t$, $\omega_{t,k}$ denotes its $k$-th operation, and $\rightarrow$ indicates that upstream design commitments define the geometric and functional constraints for downstream execution. For example, consider a picnic table whose attached benches must be made height-adjustable while keeping the tabletop and legs unchanged. This first requires designing a mechanism to raise, lower, and lock the benches. Its geometry dictates how it mounts onto the existing table frame, and the resulting assembly determines whether it avoids colliding with the table legs during adjustment while keeping the benches stably supported and locked across target heights. Part design thus constrains assembly, and assembly in turn constrains motion and structural verification, requiring the agent to solve the workflow as a coupled engineering problem rather than independent edits.
To construct such briefs at scale while maintaining domain rigor, we prompt an MLLM to draft an initial brief from each accepted configuration and its reference materials. Given the subtlety of multi-stage coupling, we invite domain experts to review and directly revise each draft to (i) verify logical coupling across operations so that the intervention $\delta_t$ propagates throughout the workflow, and (ii) eliminate shortcut paths that would allow an agent to bypass the intended operation chain. Finally, an MLLM converts the expert-revised brief and configuration into the final instruction $q_t$.

\subsection{Multi-Dimensional Verifiable Checklists}
\label{sec:checklist}

Assignments in \benchname often admit multiple valid implementations while imposing complex, fine-grained constraints. A single holistic score can therefore overlook specific failures and yield overly lenient assessments.  Inspired by rubric-based evaluation~\citep{hashemi2024llm,yu2026specv,wang2026refcraft}, we translate assignment requirements into a checklist of verifiable items. To capture overall design soundness alongside detailed requirement fulfillment, we organize check items along three dimensions.
\textbf{Engineering quality (\textit{Eng.})} assesses how sensibly the design is realized, including whether it can be fabricated, assembled, operated, and maintained without unnecessary difficulty.
\textbf{Visual quality (\textit{Vis.})} assesses the geometric coherence of the artifact and how clearly the delivered views communicate the design.
\textbf{Functional correctness (\textit{Fun.})} assesses whether required components and mechanisms fulfill their intended operational roles.
Together, these three dimensions form the assignment checklist: $\mathcal{C}_t = \mathcal{C}_t^{\textit{Fun.}} \mathbin{\dot\cup} \mathcal{C}_t^{\textit{Eng.}} \mathbin{\dot\cup} \mathcal{C}_t^{\textit{Vis.}}$.

We use an MLLM to generate each checklist, where every item $c_{tk} \in \mathcal{C}_t$ is a self-contained record specifying the requirement, its supporting span in the instruction, the evidence needed for verification, and an importance weight. To ensure checklist fidelity, a separate model performs multi-stage validation: it first audits full-checklist coverage against the assignment to supplement omitted requirements, and then inspects each item individually to prune unsupported, hallucinated, or unverifiable criteria. Finally, mirroring assignment curation, domain experts review and refine every check item to ensure technical validity and grading precision.

\section{Evaluation Protocol}
\label{sec:eval}

Evaluation in \benchname assesses whether agents can reliably turn an assignment into a usable CAD deliverable and how well the resulting design is realized (Figure~\ref{fig:construct}). All models are tested under a unified execution setup, and their deliverables are evaluated against the checklist through programmatic checks and independent agent inspection.

\subsection{Unified Evaluation Environment}
\label{sec:interaction}

We equip each evaluated model with an agent harness and run all agents within identically configured, isolated workspaces. FreeCAD~\citep{FreeCAD}, a widely used open-source CAD platform, serves as the primary modeling software, while KiCad~\citep{KiCad} is provided for electrical assignments. Agents interact with these applications through MCP tools~\citep{FreeCADMCP} and in-application Python, enabling them to inspect document objects and hierarchies, read and update parameters, create or modify features, and render views of any state for visual inspection.
All agents also receive identical, assignment-independent execution guidance covering the environment setup and unified CAD conventions, which instructs them to review the assignment, verify affected states after each edit, and save deliverables to the designated paths. During generation, each agent has access only to $(q_t, \mathcal{A}_t)$, while the checklist and evaluation checks remain withheld to prevent direct optimization against the private scoring criteria.

\subsection{Evidence-Grounded Dual-Track Assessment}
\label{sec:dual_track}

 We adopt a \textbf{dual-track evaluation protocol} that combines fixed programmatic checks with independent agent assessment. The former efficiently verifies basic delivery conditions and directly checkable requirements, while the latter iteratively inspects the submitted artifact to assess more complex functional, engineering, and visual properties.

\paragraph{Programmatic Assessment.}
CAD assignments include explicit requirements that can be verified directly and consistently, such as whether a native CAD project opens successfully and satisfies unambiguously specified dimensions. We verify these requirements programmatically to avoid overly lenient agent judgments and accelerate evaluation. During checklist finalization, we assign each item to either programmatic or agent-based assessment and specify the inspection method and applicable tolerances for programmatic items. At evaluation time, we execute these programmatic checks to score the corresponding items and filter out unreadable or empty submissions before further evaluation.

\paragraph{Agent-Based Assessment.}
Professional CAD assignments often admit multiple valid solutions, and correctness also depends on component interactions and behavior under design changes. Evaluating these properties requires inspection tailored to the submitted design. We therefore employ an independent judge agent to assess the remaining checklist items using native CAD tools. For each item, the judge identifies the relevant objects and states and gathers evidence through targeted measurements and manipulations. When a requirement concerns behavior under parameter changes or alternative assembly states, the judge modifies a working copy of the project to test the required configurations. It is also instructed to evaluate engineering quality through both native inspection and visual evidence, and to assess visual quality from the views it directly examines. 

\subsection{Hierarchical Scoring and Aggregation}
\label{sec:scoring}

We first aggregate check-item judgments across the three dimensions defined above into \textit{Fun.}, \textit{Eng.}, and \textit{Vis.}\ scores, and then combine them into an overall assignment score.

\paragraph{Category Scores.}
Since \textit{Eng.}\ and \textit{Vis.}\ involve relatively subjective judgments, each item is rated on a 0--3 scale ($y_{tk}\in\{0,\dots,3\}$), and weighted averaging yields $S_t^Q = 100\sum_{k\in\mathcal{C}_t^Q} w_{tk}(y_{tk}/3)$ for $Q\in\{\textit{Eng.},\textit{Vis.}\}$, where the normalized item weights $w_{tk}$ are assigned during checklist construction. For \textit{Fun.}, functional fulfillment is strict, so each item receives a binary verdict $y_{tk}\in\{0,1\}$. Furthermore, related functional check items are grouped into functional units $\mathcal{U}_t$, each representing a capability whose constituent conditions must all hold. We therefore score units by conjunction, $S_t^{\textit{Fun.}} = 100\sum_{u\in\mathcal{U}_t} w_{tu}\prod_{k\in u} y_{tk}$, preserving partial credit across completed capabilities while requiring each credited capability to hold in full. In addition, the most essential items are marked as \emph{critical} during checklist construction and serve as gates: a low score on any critical item caps that category score at 60, reflecting how missing a key requirement shapes human evaluators' initial impression.

\paragraph{Assignment Score.}
To consolidate the three category scores into a single assignment score, we first average \textit{Eng.}\ and \textit{Vis.}\ to obtain a design quality score. Because CAD deliverables require both detailed functional completeness and overall design quality, and a polished design remains unsatisfactory if it fails to perform its intended functions, we combine functional completion with the quality score multiplicatively rather than by averaging:
\begin{equation*}
    S_t = \frac{S_t^{\textit{Fun.}}}{100}\cdot\frac{S_t^{\textit{Eng.}} + S_t^{\textit{Vis.}}}{2}.
    \label{eq:score}
\end{equation*}
Finally, the overall score is averaged across all $T$ assignments: $S = \frac{1}{T}\sum_{t=1}^{T} S_t$. Appendix~\ref{app:aggregation} discusses this aggregation scheme in more detail.

\section{Experiments}
\label{sec:experiments}

\subsection{Experimental Setup}
\label{sec:experimental-setup}

We evaluate twelve frontier multimodal foundation models: GPT-6 Astra~\citep{openai2026gpt6astra}, Claude Fable 5.1~\citep{anthropic2026fable51}, Gemini 4 Carbon~\citep{google2026gemini4carbon}, GPT-6.1 Sol~\citep{openai2026gpt61sol}, Claude Opus 5.5~\citep{anthropic2026opus55}, Gemini 4 Argon~\citep{google2026gemini4argon}, Qwen3.8-Max~\citep{qwen38}, Hy4~\citep{tencent2026hy4}, Kimi K3.1 Pro~\citep{moonshot2026k31pro}, GLM-5.3-Flash~\citep{zai2026glm53flash}, DeepSeek-V4.1-Flash~\citep{deepseek2026v41flash}, and Seed2.1 Pro~\citep{bytedance2026seed21}\footnote{We use its latest 260915 version.}. Among them, GPT-6 Astra and GPT-6.1 Sol run on Codex CLI~\citep{openaiCodexCLI}, while the remaining models use the Claude Code~\citep{anthropicClaudeCode} harness. All models are evaluated at their highest reasoning effort. Check items are generated by Claude Opus 5.5~\citep{anthropic2026opus55} and verified by GPT-6.1 Sol~\citep{openai2026gpt61sol}, with GPT-6 Astra~\citep{openai2026gpt6astra} serving as the judge agent. We report the overall score alongside its three constituent metrics. Appendix~\ref{app:eval-setup} details the experimental setup. Appendices~\ref{app:judge} and~\ref{app:ablations} analyze judge and harness sensitivity, respectively.

\begin{table}[t]
    \centering
    \caption{\textbf{Results of frontier models on the \benchname benchmark.}
We report the overall score and three component scores: functional correctness (\textit{Fun.}), engineering quality (\textit{Eng.}), and visual quality (\textit{Vis.}).
Rollout statistics include per-assignment averages for generation-stage turns, total tokens (as reported), and tool calls. Bold and underlined values indicate the best and second-best entries in each column, respectively (higher scores and lower resource counts).}
    \label{tab:main_results}
    \cadTableSetup\arrayrulecolor{cadRule}
    \setlength{\tabcolsep}{2.5pt}
    \renewcommand{\arraystretch}{1.56}
    \begin{tabular}{
        >{\raggedright\arraybackslash}p{\dimexpr.240\linewidth-2\tabcolsep\relax}
        >{\centering\arraybackslash}p{\dimexpr.120\linewidth-2\tabcolsep\relax}
        *{3}{>{\centering\arraybackslash}p{\dimexpr.095\linewidth-2\tabcolsep\relax}}
        >{\centering\arraybackslash}p{\dimexpr.095\linewidth-2\tabcolsep\relax}
        >{\centering\arraybackslash}p{\dimexpr.140\linewidth-2\tabcolsep\relax}
        >{\centering\arraybackslash}p{\dimexpr.120\linewidth-2\tabcolsep\relax}
    }
    \toprule
    & \multicolumn{4}{c}{\textcolor{cadInk}{\textbf{Evaluation}}}
      & \multicolumn{3}{c@{}}{\textcolor{cadInk}{\textbf{Rollout Statistics}}}\\
    \cmidrule(lr){2-5}\cmidrule(l){6-8}
    \rowcolor{cadHeader}
    \textbf{Model} & \textbf{Overall} $\uparrow$ & Fun. $\uparrow$ & Eng. $\uparrow$ & Vis. $\uparrow$
    & Turns & \textbf{Tokens (M)}$^{\dagger}$ & Tool calls \\
    \midrule
    \rowcolor{cadRow}
    \cadmodel{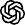}{GPT-6 Astra} & \cadbar{cadOverallFill}{0.719300}{\textbf{71.93}} & \textbf{94.42} & \textbf{77.52} & \underline{74.47} & 88.4 & \cadbar{cadTokenFill}{0.205544}{9.12} & \underline{99.4} \\
    \cadmodel{openai}{GPT-6.1 Sol} & \cadbar{cadOverallFill}{0.692200}{\underline{69.22}} & \underline{91.77} & \underline{76.91} & 72.54 & 101.5 & \cadbar{cadTokenFill}{0.248817}{11.04} & 114.7 \\
    \rowcolor{cadRow}
    \cadmodel{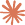}{Claude Opus 5.5} & \cadbar{cadOverallFill}{0.661100}{66.11} & 86.10 & 75.05 & \textbf{74.63} & 163.6 & \cadbar{cadTokenFill}{1.000000}{44.37} & 193.4 \\
    \cadmodel{claude}{Claude Fable 5.1} & \cadbar{cadOverallFill}{0.524200}{52.42} & 74.96 & 68.03 & 70.78 & 76.6 & \cadbar{cadTokenFill}{0.194726}{8.64} & 105.2 \\
    \rowcolor{cadRow}
    \cadmodel{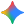}{Gemini 4 Carbon} & \cadbar{cadOverallFill}{0.462500}{46.25} & 67.42 & 63.21 & 72.39 & \underline{73.1} & \cadbar{cadTokenFill}{0.151454}{\underline{6.72}} & 110.0 \\
    \cadmodel{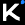}{Kimi K3.1 Pro} & \cadbar{cadOverallFill}{0.430200}{43.02} & 64.68 & 61.03 & 68.72 & 133.2 & \cadbar{cadTokenFill}{0.306964}{13.62} & 179.1 \\
    \rowcolor{cadRow}
    \cadmodel{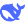}{DeepSeek-V4.1-Flash} & \cadbar{cadOverallFill}{0.376000}{37.60} & 58.62 & 59.69 & 67.07 & 296.9 & \cadbar{cadTokenFill}{0.735632}{32.64} & 318.2 \\
    \cadmodel{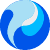}{Hy4} & \cadbar{cadOverallFill}{0.304400}{30.44} & 50.14 & 54.30 & 64.88 & 120.4 & \cadbar{cadTokenFill}{0.293442}{13.02} & 126.8 \\
    \rowcolor{cadRow}
    \cadmodel{gemini}{Gemini 4 Argon} & \cadbar{cadOverallFill}{0.283000}{28.30} & 46.24 & 53.78 & 65.83 & \textbf{41.2} & \cadbar{cadTokenFill}{0.085643}{\textbf{3.80}} & \textbf{59.6} \\
    \cadmodel{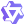}{Qwen3.8-Max} & \cadbar{cadOverallFill}{0.256700}{25.67} & 43.32 & 53.67 & 62.03 & 117.5 & \cadbar{cadTokenFill}{0.285328}{12.66} & 134.5 \\
    \rowcolor{cadRow}
    \cadmodel{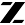}{GLM-5.3-Flash} & \cadbar{cadOverallFill}{0.229800}{22.98} & 40.09 & 49.75 & 60.65 & 176.9 & \cadbar{cadTokenFill}{0.441064}{19.57} & 198.8 \\
    \cadmodel{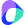}{Seed2.1 Pro} & \cadbar{cadOverallFill}{0.116700}{11.67} & 24.61 & 40.58 & 48.67 & 245.5 & \cadbar{cadTokenFill}{0.553978}{24.58} & 278.1 \\
    \bottomrule
    \end{tabular}
    \par\vspace{5pt}
    \begin{minipage}{\linewidth}
      \fontsize{8.5}{10}\selectfont
      $^{\dagger}$ Token counts are taken from API usage reports and sum input, cache-read, cache-write, output, and reasoning tokens. M denotes millions.
    \end{minipage}
\end{table}

\subsection{Main Results}

\Cref{tab:main_results} summarizes the results of 12 frontier models on \benchname, reporting overall and component scores alongside resource statistics. We highlight three key findings.

\paragraph{Professional CAD remains challenging for frontier models.}
Outside the strongest GPT and Claude models, most evaluated models obtain overall scores below 50. GPT-6 Astra leads at 71.93, whereas Seed2.1 Pro reaches only 11.67. These results reveal wide variation in current agents' ability to complete professional CAD assignments and considerable room for improvement, even for the leading model. Despite substantial advances in general model capabilities, reliably translating them into high-value professional workflows remains an open challenge.

\paragraph{Functional completion and design quality reveal different limitations.}
Functional scores vary far more widely than engineering and visual quality scores. The top three models achieve comparable quality scores, with \textit{Eng.}\ ranging from 75.05 to 77.52 and \textit{Vis.}\ from 72.54 to 74.63, yet span a noticeably wider range in functional completion. Weaker models likewise attain moderate quality scores despite substantially lower functional scores. This contrast suggests that broad world knowledge and coding proficiency enable frontier models to produce plausible, professional-looking artifacts, whereas satisfying fine-grained functional specifications remains a key bottleneck on professional tasks.

\paragraph{Higher resource consumption does not imply better performance.}
Across models, reported token usage and interaction counts do not consistently track CAD performance. GPT-6 Astra achieves the highest overall score of 71.93 with 88.4 turns and 9.12M tokens per assignment. Claude Opus 5.5 consumes 44.37M tokens, approximately 4.9 times as many, yet scores 5.82 points lower. DeepSeek-V4.1-Flash records the highest average numbers of turns (296.9) and tool calls (318.2), but reaches an overall score of only 37.60. These comparisons show that extensive interaction and token consumption can coexist with limited performance. Plotting overall score against reported token usage in \Cref{fig:overview} (bottom right) further traces the Pareto frontier, highlighting distinct efficiency profiles across models.

\clearpage
\begingroup\setlength{\intextsep}{8pt plus 2pt minus 1pt}
\begingroup
\setlength{\intextsep}{5pt plus 2pt minus 1pt}
\setlength{\parskip}{2pt}
\subsection{Further Analysis}
\subsubsection{Fine-grained Performance Analysis}
\begin{figure}[H]
    \centering
    \includegraphics[width=.486\linewidth,trim=0 137.3bp 0 0,clip]{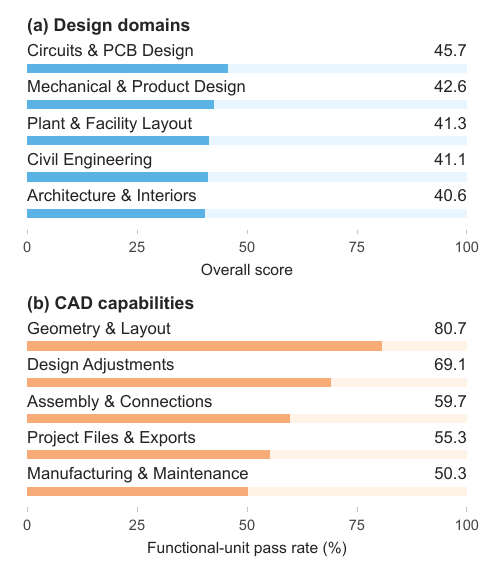}\hfill
    \includegraphics[width=.486\linewidth,trim=0 0 0 134.86bp,clip]{figures/domain_function_average.pdf}
    \caption{\textbf{Performance across domains and functional capabilities.}
(a) Overall scores by domain.
(b) Pass rates for intact functional units by functional capability.}
    \label{fig:finegrained-performance}
\end{figure}

Overall scores may conceal fine-grained patterns in current agents' progress on CAD tasks.
We therefore analyze performance across design domains and CAD capabilities by averaging the model-specific means within each group.
\Cref{fig:finegrained-performance}(a) shows that professional CAD remains uniformly challenging across all five domains (40.6 to 45.7): Circuits \& PCB Design achieves a modestly higher score (45.7), perhaps benefiting from standardized footprints and explicit topological rules, whereas large-scale spatial domains such as Plant \& Facility Layout (41.3), Civil Engineering (41.1), and Architecture \& Interiors (40.6) score slightly lower.
\Cref{fig:finegrained-performance}(b) reveals a steady decline from basic modeling to downstream engineering requirements: Geometry \& Layout reaches an 80.7\% functional-unit pass rate, whereas Assembly \& Connections drops to 59.7\%, Project Files \& Exports to 55.3\%, and Manufacturing \& Maintenance to 50.3\%.
Thus, while many models can construct basic shapes and spatial layouts, they remain far from reliably producing valid, manufacturable CAD deliverables.

\subsubsection{Workflow and Interface Analysis}
\label{sec:workflow}
\begin{table}[H]
    \centering
    \caption{\textbf{Workflow and interface comparison on a subset.} Parentheses show changes from the baseline.}
    \label{tab:workflow-continuation}
    \cadTableSetup
    \newcommand{\impro}[1]{\,{\small\textcolor{cadGain}{($+#1$)}}}
    \newcommand{\degra}[1]{\,{\small\textcolor{cadLoss}{($-#1$)}}}
    \renewcommand{\arraystretch}{1.36}
    \begin{tabularx}{\linewidth}{>{\raggedright\arraybackslash}p{.20\linewidth}>{\centering\arraybackslash}p{.115\linewidth}*{3}{>{\centering\arraybackslash}X}}
        \toprule
        \rowcolor{cadHeader}
        \textbf{Model} & \textbf{Baseline} & \textbf{Continuation} & \textbf{CadQuery} & \textbf{GUI} \\
        \midrule
        \cadmodel{openai}{GPT-6.1 Sol} & 68.41 & 69.94\impro{1.53} & 51.80\degra{16.61} & 42.98\degra{25.43} \\
        \cadmodel{qwen}{Qwen3.8-Max} & 26.32 & 34.80\impro{8.48} & 17.76\degra{8.56} & 12.13\degra{14.19} \\
        \bottomrule
    \end{tabularx}
\end{table}

In professional CAD, proficiency in isolated operations does not guarantee reliable execution across multi-stage workflows, where early errors can compound downstream. We study this effect on a subset by comparing full-workflow execution from the original inputs against continuation from an intermediate native CAD project produced by GPT-6 Astra. Both settings share identical final requirements and are evaluated strictly on downstream checklist items, with pre-supplied upstream work receiving no credit. As shown in Table~\ref{tab:workflow-continuation}, starting from a clean intermediate state substantially boosts Qwen3.8-Max (26.32 to 34.80) and yields a consistent gain even for powerful GPT-6.1 Sol (68.41 to 69.94). Conversely, these gains indicate that models often struggle not with individual modeling stages themselves, but with maintaining coherence across long-horizon workflows.
We also examine how interaction interfaces shape artifact quality on the same subset. Relative to the full-workflow baseline on the same items, Table~\ref{tab:workflow-continuation} shows steep drops under both CadQuery-only (51.80 and 17.76) and GUI-only (42.98 and 12.13) settings. Closer inspection shows that CadQuery-only generation can produce plausible base geometry but loses substantial credit on parametric definitions, feature trees, and editability requirements, whereas GUI-only interaction struggles with basic functional completion and suffers from long, unstable runtimes.

\begin{table}[H]
  \cadTableSetup
  \caption{\textbf{Human evaluation agreement.} Values are Pearson correlations ($r$).}
  \label{tab:evaluation-reliability}
  \label{tab:human-validation}
  \renewcommand{\arraystretch}{1.08}
  \setlength{\aboverulesep}{.3ex}
  \setlength{\belowrulesep}{.4ex}
  \begin{tabularx}{\linewidth}{>{\raggedright\arraybackslash}p{.38\linewidth}*{2}{>{\centering\arraybackslash}X}}
    \toprule
    \textbf{Category} & \textbf{Human--Human} & \textbf{Evaluator--Expert} \\
    \midrule
    \rowcolor{cadHeader}
    \multicolumn{3}{l}{\strut\textbf{(a) Check-item correlation}} \\
    \quad Functional (\textit{Fun.}) & \textbf{0.84} & \textbf{0.79} \\
    \quad Engineering (\textit{Eng.}) & 0.69 & 0.73 \\
    \quad Visual (\textit{Vis.}) & 0.59 & 0.57 \\
    \midrule
    \rowcolor{cadHeader}
    \multicolumn{3}{l}{\strut\textbf{(b) Holistic-score correlation}} \\
    \quad Overall artifact quality & 0.92 & 0.74 \\
    \bottomrule
  \end{tabularx}
\end{table}

\endgroup

\begin{figure}[H]
    \centering
    \includegraphics[width=.97\textwidth]{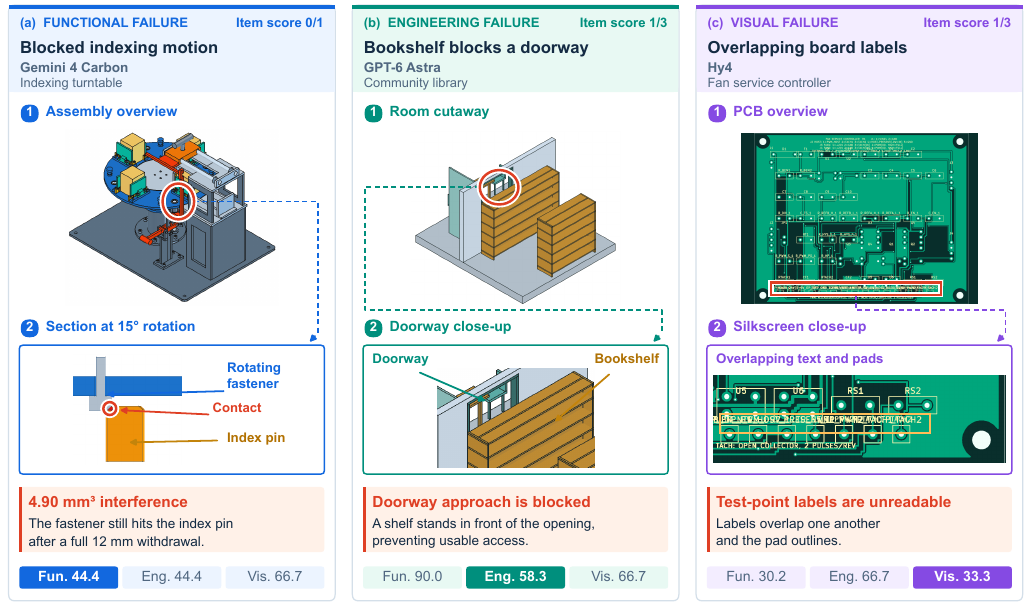}
    \caption{\textbf{Failure cases in functional correctness, engineering quality, and visual quality.}
(a) A rotating fastener in an indexing turntable collides with the index pin.
(b) A tall bookshelf placed directly in front of a doorway obstructs access.
(c) Overlapping PCB silkscreen text and pad outlines make test-point labels unreadable.}
    \label{fig:qualitative-failure-cases}
\end{figure}

\endgroup
\subsubsection{Evaluation Reliability and Qualitative Analysis}
\label{sec:reliability}

To assess the reliability of our evaluation protocol, we sample artifacts from 100 model--assignment pairs and recruit ten CAD experts to evaluate each artifact independently. Experts assess each artifact in two ways: grading individual items against the \benchname{} checklist to measure fine-grained check-item agreement, and assigning a direct holistic score to examine alignment between expert preferences and our aggregated scores. As shown in Table~\ref{tab:human-validation}, both human--human and evaluator--expert evaluations exhibit strong holistic consistency on overall artifact quality, achieving Pearson correlations of $0.92$ and $0.74$, respectively. Across check-item categories, agreement is highest for functional correctness and moderately lower for engineering and visual quality. This pattern is expected as engineering and visual assessments involve more open-ended judgment than binary functional checks.

\Cref{fig:qualitative-failure-cases} illustrates representative model-generated artifacts alongside the defects identified by our evaluator. While current models often produce globally plausible structures, closer inspection reveals critical defects across different dimensions. Specifically, in \Cref{fig:qualitative-failure-cases}(a), a rotating fastener in an indexing turntable still collides with the index pin ($4.90\,\text{mm}^3$ interference at $15^\circ$) even after retracting its full $12\,\text{mm}$ to clear rotation. In (b), a tall bookshelf stands directly in front of a doorway, obstructing usable access despite high functional completion. Finally, in (c), printed PCB text labels (silkscreen) overlap one another and cross over solder-pad outlines, rendering test-point markings unreadable. Together, these cases show that current agents still struggle with motion clearance, practical usability, and visual legibility, which our evaluator effectively captures.

\section{Conclusion}
\label{sec:conclusion}

In this work, we introduced \benchname, a benchmark of 130 assignments across five domains for evaluating multimodal agents on end-to-end professional CAD workflows in native design environments. Paired with an expert-validated dual-track protocol covering functional correctness, engineering quality, and visual quality, \benchname assesses whether agents can turn heterogeneous engineering inputs into coherent deliverables. Evaluations across twelve frontier models show that competence in basic geometric construction does not yet translate into reliable workflow completion, with persistent bottlenecks in long-horizon coherence, assembly constraints, project exports, and manufacturing preparation. Human evaluation further shows that our scores align with expert judgments, supporting the use of our evaluation protocol. We hope \benchname will support the development of multimodal agents capable of translating complex professional requirements into dependable engineering deliverables.

\section*{LLM Usage Statement}
We used GPT-6 Astra, GPT-6.1 Sol, and Opus 5.5 for benchmark construction, including the creation and review of assignments and check items, and GPT-6 Astra for agent-based evaluation. AI assistants, including GPT-series models, also supported coding, tool implementation, and language polishing during manuscript preparation. The authors reviewed all AI-assisted content and take full responsibility for the final text, experimental claims, and research artifacts.

\bibliography{main}
\bibliographystyle{colm2024_conference}
\clearpage
\appendix
\begin{center}
  \Large\bfseries Supplementary Material
\end{center}
\section*{\centering Appendix Overview}
\begingroup
\small\setlength{\parskip}{0pt}
\definecolor{cadOverviewFill}{HTML}{EDF2F7}
\definecolor{cadOverviewInk}{HTML}{3B5B6E}
\setlength{\fboxsep}{4pt}
\newcommand{\cadovheading}[2]{%
  \par\vspace{3pt}\noindent\colorbox{cadOverviewFill}{%
    \parbox{\dimexpr\linewidth-2\fboxsep\relax}{%
      \strut\hyperref[#1]{\textcolor{black}{\bfseries Appendix~\ref*{#1}.\enspace #2}}}}%
  \par\vspace{2pt}}
\newcommand{\cadoventry}[2]{%
  \noindent\hspace*{0.6em}\makebox[2.8em][l]{\hyperref[#1]{\textcolor{cadOverviewInk}{\bfseries\ref*{#1}}}}%
  \hyperref[#1]{\textcolor{black}{#2}}\hfill\textcolor{cadOverviewInk}{\pageref{#1}}\hspace*{.6em}\par\vspace{3.8pt}}
\noindent This supplementary material is organized into four sections:\par\vspace{2pt}
\cadovheading{app:benchmark}{Benchmark Details}
\cadoventry{app:composition}{Domain Taxonomy and Benchmark Statistics}
\cadoventry{app:context-source}{Sources and Preparation of Task Context}
\cadoventry{app:checklists}{Checklist Specification and Rubric Criteria}
\cadovheading{app:eval-setup}{Evaluation Protocol and Experimental Setup}
\cadoventry{app:execution}{Unified Execution Environment and Model Configurations}
\cadoventry{app:inspection}{Judge Agent and Expert Evaluation Protocols}
\cadovheading{app:additional-experiments}{Additional Experimental Analyses}
\cadoventry{app:domains}{Performance Breakdown}
\cadoventry{app:agent-behavior}{Agent Behavior Analysis}
\cadoventry{app:aggregation}{Score Aggregation Sensitivity and Component Trade-Offs}
\cadoventry{app:judge}{Judge Sensitivity and Repeatability}
\cadoventry{app:ablations}{Multi-Rollout Stability and Agent Harness Sensitivity}
\cadoventry{app:workflow}{Workflow Continuation and Interface Analysis Details}
\cadovheading{app:example}{Qualitative Examples and Gallery}
\cadoventry{app:task-examples}{Representative Assignments: Instructions, Context, and Deliverables}
\cadoventry{app:example-workflow}{End-to-End Trajectory and Independent Native Evaluation}
\cadoventry{app:example-failure}{Failure Case Analysis: Obstructed Drainage Outlet}
\cadoventry{app:gallery}{Cross-Domain Deliverable Gallery}
\endgroup

\section{Benchmark Details}
\label{app:benchmark}

\subsection{Domain Taxonomy and Benchmark Statistics}
\label{app:composition}

\begin{figure}[t]
\centering
\includegraphics[width=\textwidth]{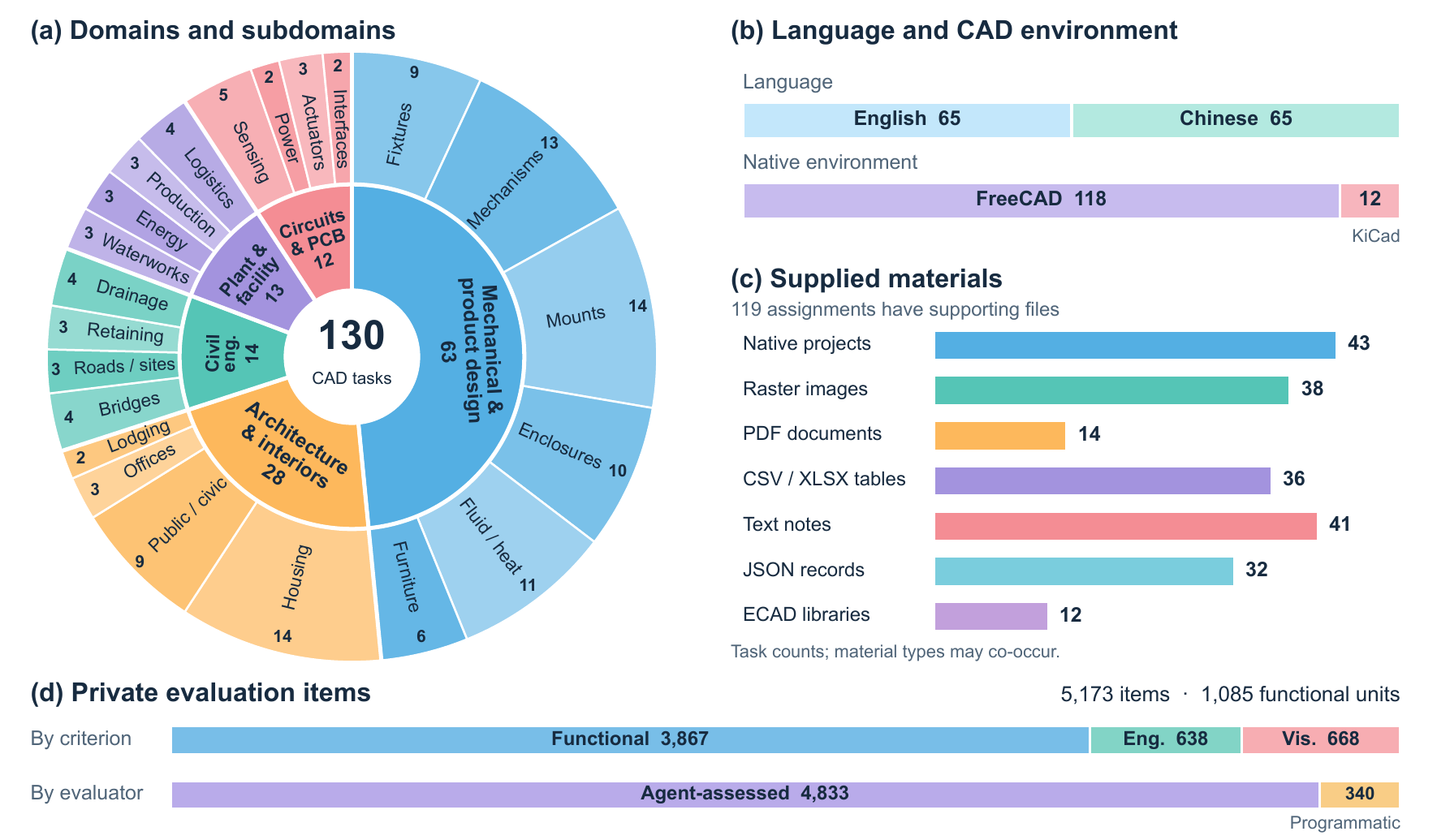}
\caption{\textbf{Detailed statistics of \benchname{}.} (a) Distribution of the 130 assignments across five engineering domains and 22 subdomains. (b) Balance across instruction languages and native CAD environments. (c) Multimodal supporting materials supplied across assignments, where multiple modalities frequently co-occur within a single task. (d) Breakdown of the 5,173 private checklist items and 1,085 conjunctive functional units by evaluation dimension and assessment track.}
\label{fig:supp-benchmark-statistics}
\end{figure}

Figure~\ref{fig:supp-benchmark-statistics} details the composition of \benchname{}. The benchmark comprises 130 professional CAD assignments spanning five engineering domains and 22 subdomains: Mechanical \& Product Design (63 assignments), Architecture \& Interiors (28), Civil Engineering (14), Plant \& Facility Layout (13), and Circuits \& PCB Design (12). English and Chinese instructions are balanced equally (65 each). Geometric and spatial assignments (118) are executed in FreeCAD, while electrical assignments (12) require schematic capture and PCB layout in KiCad.

Supporting materials $\mathcal{A}_t$ accompany 119 of the 130 assignments, frequently combining heterogeneous modalities within a single engineering commission. Specifically, 43 assignments provide existing native CAD projects (\texttt{.FCStd} or KiCad schematics and boards), 41 include technical notes, 38 provide annotated raster images or drawings, 36 include tabular specifications (\texttt{.csv}/\texttt{.xlsx}), 32 supply structured JSON records, 14 attach PDF reference documents, and all 12 electrical assignments include task-specific ECAD symbol and footprint libraries. These 43 assignments, approximately one-third of the benchmark, require inspecting, preserving, and extending existing engineering assets rather than starting from an empty workspace.

For fine-grained evaluation, \benchname{} specifies 5,173 private check items across the 130 assignments (17 to 78 items per assignment, with a median of 35). Among these, 3,867 items evaluate functional correctness (\textit{Fun.}) and are grouped into 1,085 conjunctive functional units, while 638 and 668 items evaluate engineering quality (\textit{Eng.}) and visual quality (\textit{Vis.}), respectively. By assessment track, 340 deterministic checks run programmatically and 4,833 items are assessed by the independent judge agent. Because scores are normalized within each assignment prior to benchmark-level averaging, variation in checklist length reflects task complexity without skewing assignment weights.

\subsection{Sources and Preparation of Task Context}
\label{app:context-source}

Supporting materials $\mathcal{A}_t$ integrate four complementary sources: curated in-house engineering assets, adapted public CAD references, cross-verified technical specifications, and programmatically instantiated context packages.

\paragraph{In-House Engineering Assets.}
Eighteen assignments build directly upon editable FreeCAD assemblies from our in-house CAD repository paired with reference viewport renders, providing structured multi-part geometry for modification and retrofit workflows. Eight additional assignments incorporate multi-view engineering drawings and local detail sheets from our internal drafting collection, requiring agents to recover exact datum relationships and dimensional tolerances before modeling.

\paragraph{Public Reference Collections.}
Three mechanical assignments adapt component sheets (\texttt{8020CM-012}, \texttt{8020CM-074-L}, and \texttt{ARC-20-P}) from the VriMech desktop CNC mill package.\footnote{\url{https://vrimech.com/designs/}} Four assignments incorporate multi-view renders from Zero-to-CAD 1M\footnote{\url{https://huggingface.co/datasets/ADSKAILab/Zero-To-CAD-1m}, \url{https://arxiv.org/abs/2604.24479}} as visual references while withholding all underlying CAD programs and STEP solids. Another 21 assignments draw high-level scenario inspiration from CAD 1000 Hours,\footnote{\url{https://huggingface.co/datasets/markov-ai/cad-1000-hours}} with all dimensional parameters, mating constraints, and deliverable obligations authored from scratch.

\paragraph{Specification Authoring and Cross-Verification.}
Technical briefs, tabular schedules, and interface specifications are drafted and cross-checked through a multi-stage authoring pipeline combining GPT-6 Astra, GPT-6.1 Sol, and Claude Opus 5.5 across specification authoring, bilingual harmonization, and independent review, followed by expert verification. Every generated Markdown, JSON, PDF, and XLSX document is audited against the accompanying CAD geometry to ensure dimensional consistency, unambiguous datum definitions, and conflict-free constraints.

\clearpage
\paragraph{Programmatically Constructed Context.}
For spatial planning, civil infrastructure, and facility layout tasks, parametric Python generators instantiate editable FreeCAD building shells, structural frames, terrain contours, bridge abutments, and equipment envelopes alongside synchronized coordinate schedules and dimensioned 2D plans. Similarly, electrical task packages programmatically generate matched datasheet cards, custom KiCad symbol and footprint libraries, and partially populated schematics or PCB outlines with fixed connector interfaces. Every synthesized input project undergoes round-trip native reload and geometry validation prior to packaging, while private checklists and grading scripts remain strictly isolated.

\subsection{Checklist Specification and Rubric Criteria}
\label{app:checklists}

Each checklist item $c_{tk} \in \mathcal{C}_t$ is stored as a self-contained verification record comprising four fields: (i) the target requirement, (ii) its grounding span in the public assignment $(q_t, \mathcal{A}_t)$, (iii) the required native or visual evidence, and (iv) an importance weight $w_{tk}$ together with a binary criticality flag. Grounding every check item in $(q_t, \mathcal{A}_t)$ guarantees zero hidden requirements, while phrasing verification criteria in terms of observable geometric, topological, or electrical outcomes accommodates diverse valid designs.

\paragraph{Functional Units and Anchored Quality Scales.} Functional items ($y_{tk} \in \{0,1\}$) capture strict operational obligations. Related conditions that jointly define a single capability---such as reaching a target elevation, locking securely without solid interference, and maintaining clearance across an adjustment range---are grouped into a functional unit $u \in \mathcal{U}_t$ and scored by conjunction ($\prod_{k \in u} y_{tk}$). This prevents agents from collecting most of a capability's credit by satisfying trivial preconditions while failing the core mechanism.

For \textit{Eng.}\ and \textit{Vis.}, each item is graded on an anchored 0--3 ordinal scale:
\begin{itemize}
    \item \textbf{0 (Absent or Defeated):} The target aspect is missing, non-functional, or severely compromised (\eg, unmanufacturable floating solids, obstructed access, or illegible views).
    \item \textbf{1 (Major Deficiencies):} The design intent is partially recognizable, but substantial fabrication, assembly, usability, or visual clarity flaws remain.
    \item \textbf{2 (Competent Realization):} The deliverable satisfies practical engineering or visual communication standards with at most minor imperfections.
    \item \textbf{3 (Exemplary Realization):} Well-structured, manufacturable, and maintainable realization (for \textit{Eng.}), or clean, coherent geometry and clear visual presentation across views (for \textit{Vis.}).
\end{itemize}
Items marked as \emph{critical} capture essential requirements whose failure compromises practical acceptability. Failing a binary critical item in \textit{Fun.}, or scoring below the competent level ($<2$) on a critical item in \textit{Eng.}\ or \textit{Vis.}, caps the corresponding category score at 60.

\begin{table}[H]
\centering
\small
\caption{\textbf{Core evaluation guidelines for the independent judge agent.} Left: native CAD inspection rules governing geometric, electrical, and parametric verification. Right: item-level grading principles for binary functional checks and anchored 0--3 quality scales.}
\label{tab:supp-review-prompts}
\begingroup
\definecolor{reviewBlue}{HTML}{315A7B}
\definecolor{reviewTeal}{HTML}{2F6862}
\definecolor{reviewHeadBlue}{HTML}{E7EFF7}
\definecolor{reviewHeadTeal}{HTML}{E6F1EE}
\definecolor{reviewBodyBlue}{HTML}{F7FAFD}
\definecolor{reviewBodyTeal}{HTML}{F7FBFA}
\definecolor{reviewRule}{HTML}{7892A0}
\arrayrulecolor{reviewRule}
\setlength{\tabcolsep}{8pt}
\begin{tabular}{@{}>{\columncolor{reviewBodyBlue}[0pt][\tabcolsep]}p{\dimexpr.5\linewidth-\tabcolsep\relax}>{\columncolor{reviewBodyTeal}[\tabcolsep][0pt]}p{\dimexpr.5\linewidth-\tabcolsep\relax}@{}}
\toprule
\cellcolor{reviewHeadBlue}\rule[-0.7ex]{0pt}{3.2ex}\textcolor{reviewBlue}{\textbf{Evidence Acquisition \& Native Inspection}} & \cellcolor{reviewHeadTeal}\textcolor{reviewTeal}{\textbf{Item-Level Grading \& Scale Calibration}} \\
\midrule
\textcolor{reviewBlue}{\textbf{1. Treat candidate files as claims to verify.}} Object names, parameter labels, and accompanying notes in the submission help locate components, but never substitute for direct geometric or electrical verification.\par\smallskip
\textcolor{reviewBlue}{\textbf{2. Match evidence to the check dimension.}} Use native CAD queries, solid-intersection tests, and exact measurements for \textit{Fun.}\ and \textit{Eng.}\ criteria, while assessing \textit{Vis.}\ directly from rendered views and exported drawings.\par\smallskip
\textcolor{reviewBlue}{\textbf{3. Test interventions on working copies.}} Never modify or repair the submitted project in place. Duplicate the native file before testing parameter updates, motion ranges, or service-state configurations. &
\textcolor{reviewTeal}{\textbf{1. Grade each item independently.}} Score every check item strictly against its stated rubric criterion and required evidence, without adjusting item grades toward a target overall score.\par\smallskip
\textcolor{reviewTeal}{\textbf{2. Apply anchored category scales.}} Assign binary $\{0,1\}$ verdicts to \textit{Fun.}\ items, and rate \textit{Eng.}\ and \textit{Vis.}\ items on the anchored 0--3 scale across the full range warranted by observed evidence.\par\smallskip
\textcolor{reviewTeal}{\textbf{3. Avoid cross-category double penalties.}} Do not penalize a missed functional requirement again under \textit{Eng.}\ or \textit{Vis.}\ unless the submission exhibits a distinct fabrication, usability, or visual legibility defect. \\
\bottomrule
\end{tabular}
\arrayrulecolor{black}
\endgroup
\end{table}

\clearpage
\section{Evaluation Protocol and Experimental Setup}
\label{app:eval-setup}

\subsection{Unified Execution Environment and Model Configurations}
\label{app:execution}

All twelve evaluated models interact with identically provisioned Linux workspaces running FreeCAD (v1.1.3) for geometric modeling and KiCad~9 for electronic design. Through MCP tool bindings and in-application Python execution, agents can inspect object trees and sketch constraints, construct or edit parametric features, compute bounding boxes and solid boolean intersections, run electrical/design rule checks (ERC/DRC), export deliverables (\eg, STEP, DXF, Gerber, BOM tables), and render multi-angle viewport images for visual self-inspection.

Every agent receives the same assignment-independent system guidance describing workspace conventions, coordinate conventions, and deliverable paths, alongside $(q_t, \mathcal{A}_t)$. Private checklists $\mathcal{C}_t$ and programmatic verification scripts are strictly isolated from the generation environment. GPT-6 Astra and GPT-6.1 Sol are evaluated via Codex CLI (v0.153.4), and the remaining ten models run via Claude Code (v2.1.263), all at their highest supported reasoning effort with a 12-hour wall-clock limit and a 500-turn cap per assignment. Reported token counts in Table~\ref{tab:main_results} of the main paper sum uncached input, cache-read, cache-write, visible output, and reasoning tokens without double counting provider subtotals.

\subsection{Judge Agent and Expert Evaluation Protocols}
\label{app:inspection}

\paragraph{Dual-Track Automated Evaluation.} Upon submission, programmatic checks first verify project admission (non-empty readable native files and consistent primary project binding in KiCad) and evaluate the 340 deterministic check items under predefined numerical tolerances. Unreadable or missing native deliverables receive a score of zero. For admitted submissions, an independent GPT-6 Astra judge agent inspects the saved deliverable package $\mathcal{D}_t = (P_t, X_t)$ in an isolated workspace under a 6-hour wall-clock budget and a 300-turn cap. As summarized in Table~\ref{tab:supp-review-prompts}, the judge queries native CAD structures directly for geometric and engineering verification, duplicates submitted files into working copies to test parametric updates and operating-range states without mutating the submission, and assesses visual quality strictly from rendered views and exported drawings.

\paragraph{Expert Evaluation Protocol.} To validate automated grading against human engineering judgment (\textsection~\ref{sec:reliability} and Table~\ref{tab:human-validation} of the main paper), we draw a stratified, score-blind sample of 100 model--assignment deliverables spanning all five engineering domains and model capability tiers. Each sampled submission is independently evaluated by all ten experienced CAD practitioners, who inspect its native FreeCAD/KiCad project and exported deliverables while blinded to model identity and automated scores. Each review proceeds in two stages: experts first record a holistic overall quality score (0--100) based on engineering soundness and deliverable readiness, and then grade individual items against the assignment checklist $\mathcal{C}_t$ using the identical binary (\textit{Fun.}) and anchored 0--3 (\textit{Eng.}, \textit{Vis.}) rubrics. Human--human agreement is computed across paired expert annotations, while evaluator--expert correlation compares automated judge scores against expert ratings across the same 100 deliverables.

\begin{figure}[H]
\centering
\includegraphics[width=.815\textwidth]{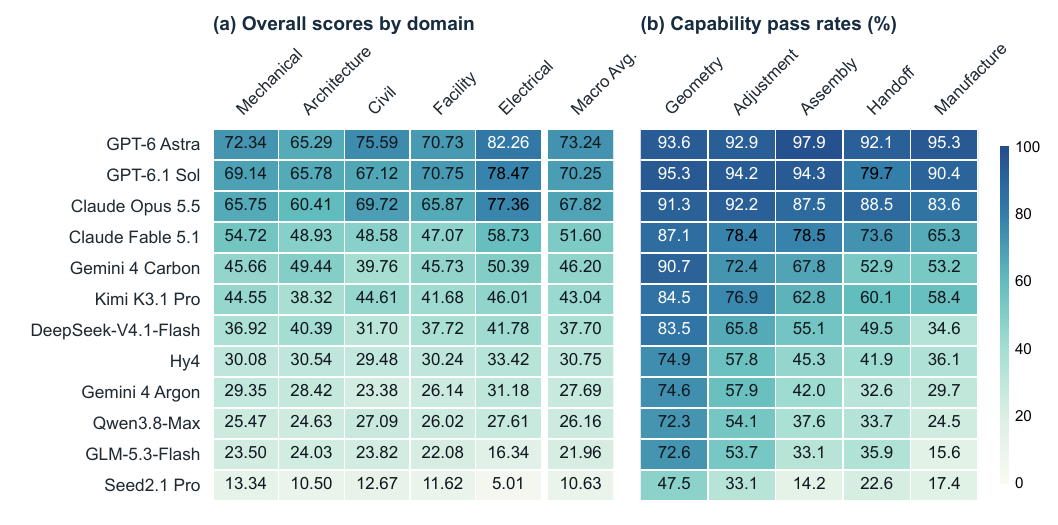}
\caption{\textbf{Fine-grained domain and capability profiles across all 12 evaluated models.} (a) Mean overall scores across the five engineering domains alongside their unweighted macro-average. (b) Conjunctive functional-unit pass rates (\%) across five CAD capability families, where a unit passes only when all constituent check items hold simultaneously.}
\label{fig:supp-domain-capabilities}
\end{figure}

\section{Additional Experimental Analyses}
\label{app:additional-experiments}

\subsection{Performance Breakdown}
\label{app:domains}

\paragraph{Performance across domains.} Figure~\ref{fig:supp-domain-capabilities}(a) compares model performance across application domains, showing largely consistent model rankings. Notably, Circuits \& PCB Design (\emph{Electrical}) reveals a pronounced performance divide between stronger and weaker models. Each of the top ten models achieves its highest domain score on Electrical, led by GPT-6 Astra (82.26), GPT-6.1 Sol (78.47), and Claude Opus 5.5 (77.36), as KiCad's explicit netlists and ERC/DRC diagnostics provide clear verification signals once an agent masters schematic-to-board synchronization. Conversely, the bottom two models obtain their lowest domain scores on the same tasks: 16.34 for GLM-5.3-Flash, and 5.01 for Seed2.1 Pro, frequently failing board admission or leaving unrouted nets. Among spatial domains, Architecture \& Interiors poses the greatest challenge for leading models, reflecting trade-offs between multi-room circulation and fixture clearance. Finally, assigning equal weights to the five domains through the Macro Avg.\ preserves the exact 12-model ranking ($\rho = 1.000$).

\paragraph{Performance across downstream capabilities.} Figure~\ref{fig:supp-domain-capabilities}(b) pinpoints where CAD competence breaks down across the capabilities. Foundational \emph{Geometry} is already broadly accessible, reaching 83.5--95.3\% unit pass rates across the top seven models and remaining at 72.3--72.6\% even for Qwen3.8-Max and GLM-5.3-Flash. Performance diverges sharply once tasks demand cross-part coordination (\emph{Assembly}), standardized deliverable packaging (\emph{Handoff}), and fabrication readiness (\emph{Manufacture}). Mid-tier models suffer severe attrition across these columns: Gemini 4 Carbon falls from 90.7\% on Geometry to 53.2\% on Manufacture, and DeepSeek-V4.1-Flash drops from 83.5\% to 34.6\%. Consequently, Kimi K3.1 Pro---despite trailing Carbon on Geometry (84.5\% vs.\ 90.7\%)---overtakes it on both Handoff (60.1\% vs.\ 52.9\%) and Manufacture (58.4\% vs.\ 53.2\%). Even at the frontier, capability profiles remain distinct: GPT-6 Astra is the only model sustaining $>92\%$ across all five families (92.1--97.9\%), whereas GPT-6.1 Sol achieves the benchmark's highest Geometry pass rate (95.3\%) yet dips to 79.7\% on Handoff behind Claude Opus 5.5 (88.5\%).

\subsection{Agent Behavior Analysis}
\label{app:agent-behavior}
\begin{figure}[H]
\centering
\includegraphics[width=0.95\textwidth]{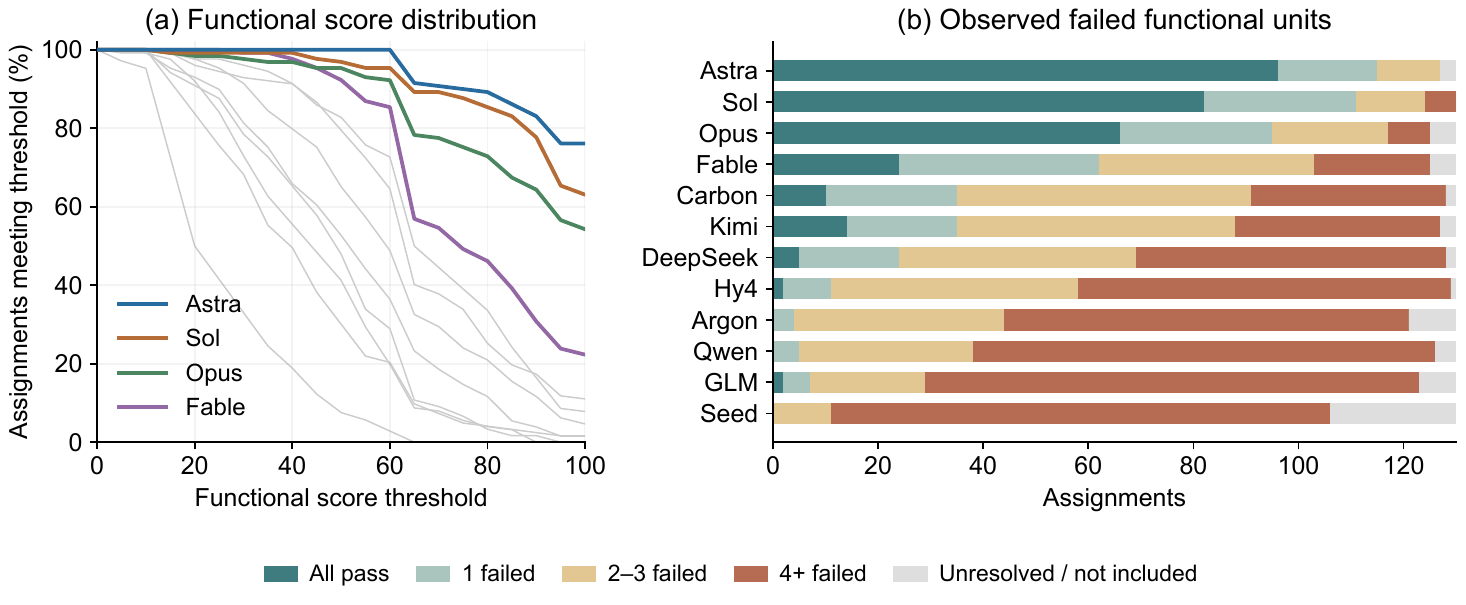}
\caption{\textbf{Functional scores and unit failures across 130 assignments per model.} (a) Percentage of assignments whose \textit{Fun.}\ score reaches each threshold. (b) Assignment counts grouped by the number of observed failed functional units. ``All pass'' requires every prescribed unit to be verified as satisfied.}
\label{fig:supp-completion}
\end{figure}
\begin{figure}[t]
\centering
\includegraphics[width=\textwidth]{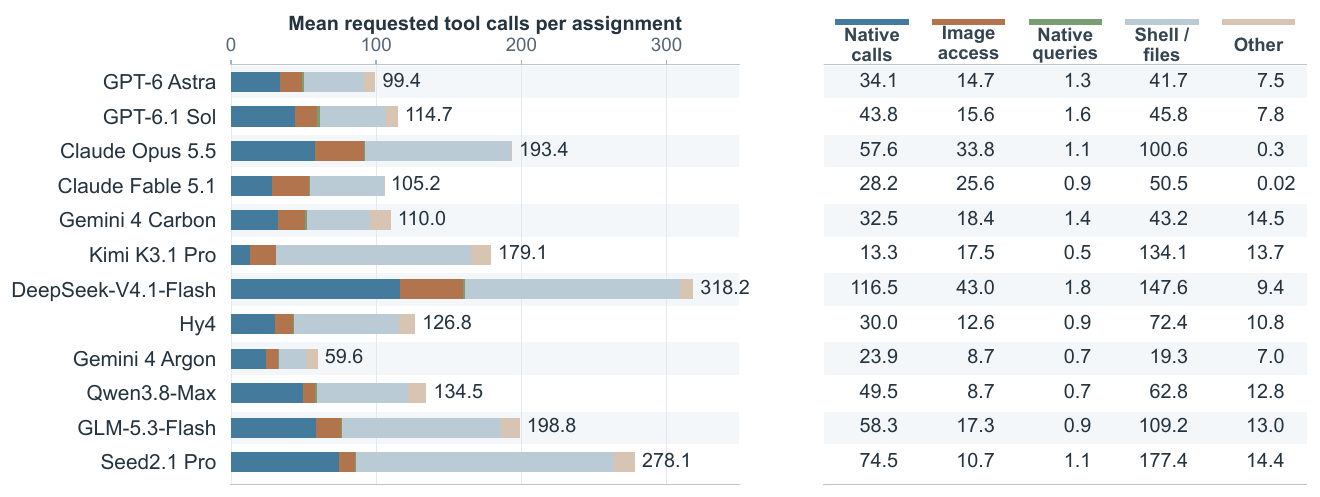}
\caption{\textbf{Tool-use composition and interaction volume across 1,560 generation trajectories.} Stacked bars show mean top-level tool calls per assignment, with totals at bar ends. The aligned columns list the five category means, with header colors matching the bar segments.}
\label{fig:supp-tool-use}
\end{figure}

\paragraph{Functional Scores and Failure Patterns.} Figure~\ref{fig:supp-completion} summarizes functional scores and unit-level failures: panel~(a) shows the percentage of assignments reaching each \textit{Fun.}\ score threshold, while panel~(b) groups assignments by the number of observed failed functional units. Higher curves indicate stronger functional scores, while larger ``All pass'' segments indicate more fully verified designs. GPT-6 Astra, GPT-6.1 Sol, and Claude Opus 5.5 maintain higher curves as the score threshold increases, although fewer assignments attain a perfect functional score. Mid- and lower-ranked models decline more rapidly and rarely satisfy all units. Panel~(b) provides a complementary view: among assignments with observed failures, the three leading models most often miss a single functional unit, whereas weaker models frequently fail several units. This pattern suggests that leading models are often limited by isolated defects in otherwise near-complete designs, while weaker models suffer broader breakdowns consistent with errors compounding across interdependent workflow stages.

\paragraph{Execution Styles and Unproductive Interaction Loops.} Figure~\ref{fig:supp-tool-use} summarizes the volume and composition of tool use during generation. Bar length indicates the mean number of calls per assignment, colored segments show the tool categories, and the aligned columns give their corresponding means. These profiles suggest two opposing failure modes among weaker agents: premature termination and cyclic over-interaction. Gemini 4 Argon's low call volume and sparse visual verification are consistent with early submission of under-built models. By contrast, DeepSeek-V4.1-Flash, Seed2.1 Pro, and GLM-5.3-Flash expend many native CAD and shell calls yet achieve limited functional completion, suggesting repeated recovery attempts that do not resolve underlying design conflicts. GPT-6 Astra and GPT-6.1 Sol show a more compact balance of construction and inspection, consistent with efficient build-and-verify cycles. Claude Opus 5.5's heavier image access and shell activity suggest more intensive visual self-checking and orchestration, while Kimi K3.1 Pro's shell-heavy profile points to a greater reliance on batch scripting than direct native MCP interaction.

\subsection{Score Aggregation Sensitivity and Component Trade-Offs}
\label{app:aggregation}
\begin{table}[H]
\centering
\cadTableSetup\renewcommand{\arraystretch}{1.18}
\caption{\textbf{Sensitivity to assignment-level score aggregation.} Each rule is applied to individual assignments before averaging across assignments for each model. \textbf{Main} reports the default multiplicative score from Table~\ref{tab:main_results} of the main paper. Bottom rows report Spearman rank correlation ($\rho$) with \textbf{Main} and Pearson correlation ($r$) with holistic expert ratings (Table~\ref{tab:human-validation} of the main paper).}
\label{tab:supp-aggregation}
\begin{tabular*}{\linewidth}{@{\extracolsep{\fill}}lrrrrr@{}}
\toprule
\textbf{Model} & \textbf{Main} & \textbf{Arith.} & \textbf{Geom.} & \textbf{Min.} & \textbf{Fun.} \\
\midrule
GPT-6 Astra & \textbf{71.93} & \textbf{82.13} & \textbf{81.35} & \textbf{70.98} & \textbf{94.42} \\
GPT-6.1 Sol & 69.22 & 80.41 & 79.48 & 68.57 & 91.77 \\
Claude Opus 5.5 & 66.11 & 78.59 & 77.84 & 67.67 & 86.10 \\
Claude Fable 5.1 & 52.42 & 71.26 & 70.45 & 60.41 & 74.96 \\
Gemini 4 Carbon & 46.25 & 67.67 & 66.67 & 56.73 & 67.42 \\
Kimi K3.1 Pro & 43.02 & 64.81 & 63.72 & 53.75 & 64.68 \\
DeepSeek-V4.1-Flash & 37.60 & 61.79 & 60.41 & 48.90 & 58.62 \\
Hy4 & 30.44 & 56.44 & 54.50 & 42.29 & 50.14 \\
Gemini 4 Argon & 28.30 & 55.28 & 53.21 & 42.04 & 46.24 \\
Qwen3.8-Max & 25.67 & 53.01 & 51.19 & 39.05 & 43.32 \\
GLM-5.3-Flash & 22.98 & 50.16 & 48.07 & 35.93 & 40.09 \\
Seed2.1 Pro & 11.67 & 37.95 & 34.02 & 21.36 & 24.61 \\
\midrule
Rank corr.\ ($\rho$ vs.\ Main) & 1.000 & 1.000 & 1.000 & 1.000 & 1.000 \\
Human agreement ($r$) & \textbf{0.743} & 0.733 & 0.734 & 0.712 & 0.737 \\
\bottomrule
\end{tabular*}
\end{table}

In \benchname{}, the overall assignment score combines functional correctness and design quality multiplicatively, $S_t = \frac{F_t}{100}\cdot\frac{E_t + V_t}{2}$, where $F_t$, $E_t$, and $V_t$ denote the gated \textit{Fun.}, \textit{Eng.}, and \textit{Vis.}\ scores. This formulation reflects the engineering intuition that functional failures substantially undermine a design regardless of its visual or structural polish. Table~\ref{tab:supp-aggregation} compares this default with four alternatives applied to each assignment: the arithmetic mean $(F_t + E_t + V_t)/3$, geometric mean $(F_tE_tV_t)^{1/3}$, minimum component $\min(F_t,E_t,V_t)$, and functional score $F_t$ alone. Consistent with \textsection~\ref{sec:scoring}, each rule is applied to individual assignments, and the resulting scores are averaged across assignments for each model. \textbf{Main} reports the default multiplicative score.

\begin{figure}[H]
\centering
\includegraphics[width=0.48\linewidth]{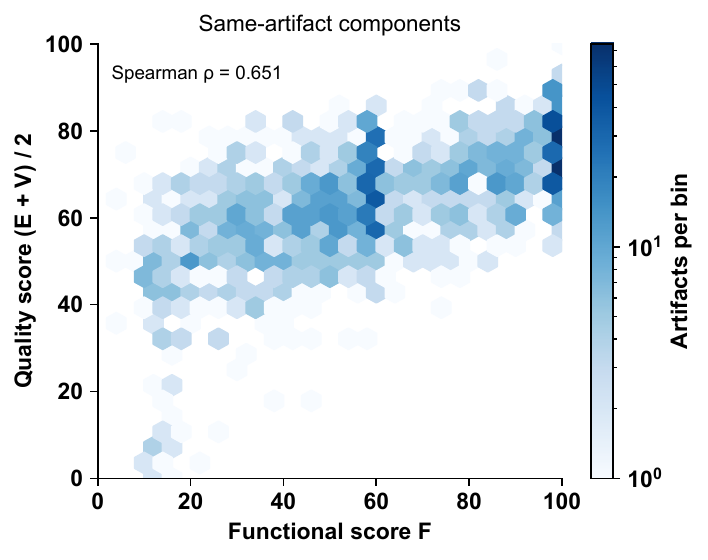}
\caption{\textbf{Joint distribution of functional correctness and design quality.} Hexagonal bins use logarithmic counts. }
\label{fig:supp-component-tradeoffs}
\end{figure}

All four alternatives preserve the full 12-model ranking (Spearman $\rho = 1.000$), with GPT-6 Astra, GPT-6.1 Sol, and Claude Opus 5.5 retaining the top three positions. Although absolute scores depend on the aggregation rule---for example, Qwen3.8-Max scores 25.67 under the default formulation, 53.01 under the arithmetic mean, and 39.05 under the minimum component---model ordering remains stable across the tested assignment-level aggregation rules. Moreover, the human-agreement row separately reports Pearson correlations with holistic expert ratings from the human evaluation in Table~\ref{tab:human-validation} of the main paper. We can see that our aggregation method achieves the strongest agreement with human judgments, supporting the effectiveness of our formulation.

Figure~\ref{fig:supp-component-tradeoffs} further illustrates the artifact-level relationship between the gated functional score $F_t$ and mean design quality $(E_t + V_t)/2$. Although the two dimensions are positively correlated ($\rho = 0.651$), 38 deliverables achieve high mean design quality ($(E_t + V_t)/2 \ge 75$) despite failing critical or widespread functional requirements ($F_t < 60$). Conversely, 13 deliverables satisfy nearly all functional units ($F_t \ge 90$) but exhibit poor structural realization or visual legibility ($(E_t + V_t)/2 < 60$). These trade-offs highlight the importance of evaluating and coupling both dimensions.

\begin{figure}[H]
\centering
\includegraphics[width=0.94\textwidth]{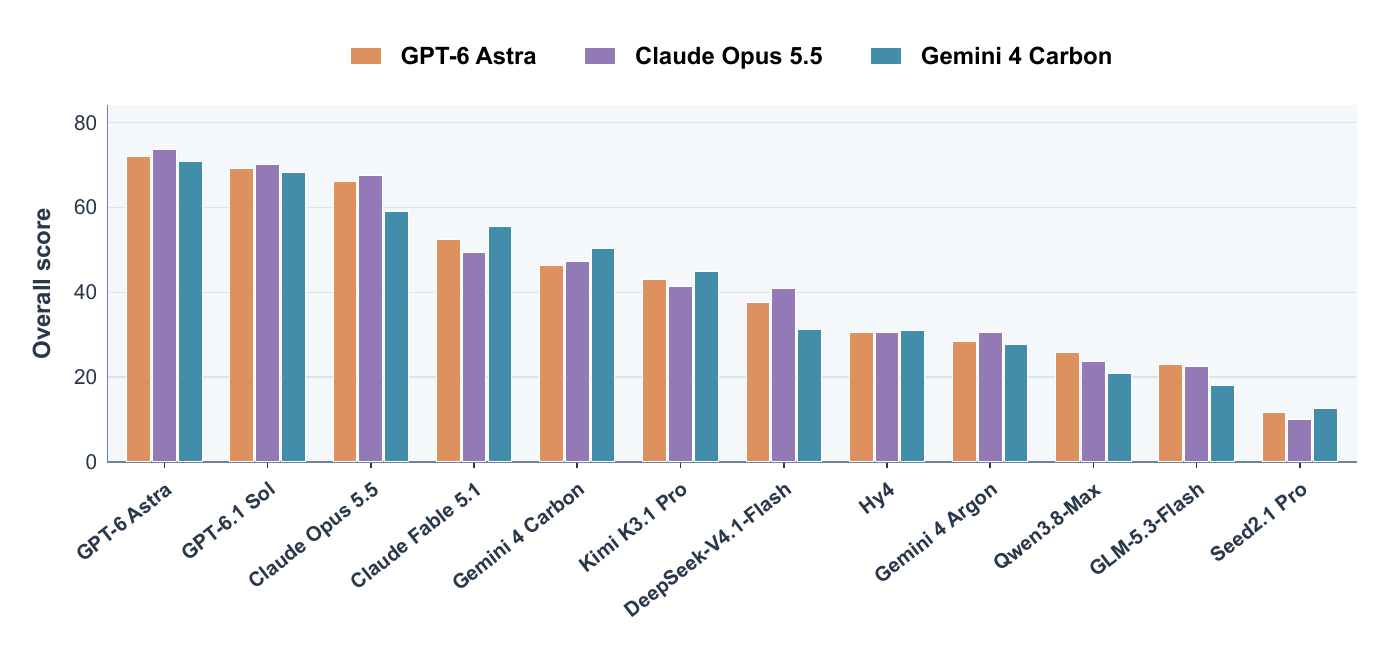}
\caption{\textbf{Cross-judge sensitivity across evaluator backbones.} Model-level overall scores evaluated under GPT-6 Astra, Claude Opus 5.5, and Gemini 4 Carbon using identical native inspection environments and frozen assignment checklists. Relative model rankings remain invariant across all three evaluators.}
\label{fig:supp-judge-sensitivity}
\end{figure}

\subsection{Judge Sensitivity and Repeatability}
\label{app:judge}

\paragraph{Cross-Judge Backbone Sensitivity.} To examine whether benchmark conclusions depend on the evaluator backbone, Figure~\ref{fig:supp-judge-sensitivity} compares model-level overall scores assigned by three frontier judge backbones---GPT-6 Astra, Claude Opus 5.5, and Gemini 4 Carbon---using identical native inspection tools and frozen checklists. We can see that Claude Opus 5.5 tracks GPT-6 Astra closely across all 12 models, with balanced score shifts in both directions, suggesting limited self-family bias. This also alleviates the concern that GPT-6 Astra ranks first because the GPT-6 Astra judge favors its own outputs. Gemini 4 Carbon exhibits slightly larger calibration offsets for some models, yet all three judge backbones produce the exact same 12-model ranking.

\paragraph{Within-Judge Repeatability.} Because agentic inspection involves multi-turn tool exploration and rendered-view interpretation, we quantify stochastic grading variance by running the independent GPT-6 Astra judge three times from clean workspaces on a stratified subset of 20 deliverables. The repeated evaluations yield a mean pairwise Spearman rank correlation of $\rho = 0.97$ and a mean absolute difference in overall scores of $1.35$ points, indicating high repeatability relative to cross-model capability gaps.

\subsection{Multi-Rollout Stability and Agent Harness Sensitivity}
\label{app:ablations}
\begin{table}[H]
\centering
\cadTableSetup
\caption{\textbf{Multi-rollout generation stability.}
Mean and range of overall scores across three independent end-to-end runs on a stratified subset of 20 assignments.}
\label{tab:supp-generation-dispersion}
\begin{tabular*}{\linewidth}{@{\extracolsep{\fill}}lcc@{}}
\toprule
\textbf{Model} & \textbf{3-Run Mean}  & \textbf{Range} \\
\midrule
GPT-6 Astra & 72.75 & 2.35  \\
Kimi K3.1 Pro & 44.62 & 1.94  \\
\bottomrule
\end{tabular*}
\end{table}

\paragraph{Multi-Rollout Generation Stability.} We evaluate end-to-end generation variance by conducting three independent rollouts from scratch for each of GPT-6 Astra and Kimi K3.1 Pro on a stratified 20-assignment subset spanning four geometric domains, under identical 12-hour, 500-turn budgets. Table~\ref{tab:supp-generation-dispersion} reports the mean and range of overall scores across the three rollouts. Both models exhibit low rollout variability relative to inter-model score differences.

\begin{table}[H]
\centering
\cadTableSetup
\caption{\textbf{Agent harness sensitivity across all 130 assignments.} Overall scores of GPT-6 Astra and Claude Opus 5.5 evaluated under both Codex CLI and Claude Code with identical native CAD tool bindings, system guidance, and generation budgets.}
\label{tab:supp-feedback-final-scores}
\begin{tabular*}{\columnwidth}{@{\extracolsep{\fill}}llc@{}}
\toprule
\textbf{Model} & \textbf{Agent Harness} & \textbf{Overall Score} \\
\midrule
GPT-6 Astra & Codex CLI & \textbf{71.93} \\
GPT-6 Astra & Claude Code & 70.85 \\
\midrule
Claude Opus 5.5 & Codex CLI & 65.24 \\
Claude Opus 5.5 & Claude Code & \textbf{66.11} \\
\bottomrule
\end{tabular*}
\end{table}

\paragraph{Agent Harness Sensitivity.} In our main evaluation (\textsection~\ref{sec:experimental-setup}), GPT-6 Astra and GPT-6.1 Sol run via Codex CLI, while the remaining ten models run via Claude Code. To verify that benchmark rankings reflect model capability rather than harness scaffolding, we evaluate GPT-6 Astra and Claude Opus 5.5 across all 130 assignments under both harnesses while holding native FreeCAD/KiCad MCP tools, system guidance, and 12-hour/500-turn budgets fixed (Table~\ref{tab:supp-feedback-final-scores}). Each model performs slightly better in its native harness ($+1.08$ points for GPT-6 Astra on Codex CLI and $+0.87$ points for Claude Opus 5.5 on Claude Code), yet harness effects remain around one point and GPT-6 Astra maintains a clear $4.74$--$6.69$ point lead over Claude Opus 5.5 under either scaffold.

\clearpage
\subsection{Workflow Continuation and Interface Analysis Details}
\label{app:workflow}

\textsection~\ref{sec:workflow} and Table~\ref{tab:workflow-continuation} of the main paper investigate error compounding across multi-stage workflows and the impact of interaction interfaces on a 20-assignment FreeCAD subset comprising 12 mechanical, 4 architectural, 2 civil, and 2 facility tasks (balanced equally between 10 English and 10 Chinese briefs).

\begin{table}[H]
\centering
\cadTableSetup
\caption{\textbf{Representative stage boundaries in the 20-assignment workflow continuation study.} Pre-supplied upstream checkpoints establish validated base geometry and coordinate frames, whereas evaluation grades strictly the downstream mechanism integration, spatial outfit, and deliverable handoff items.}
\label{tab:supp-stage-boundaries}
\begin{tabularx}{\linewidth}{@{}>{\raggedright\arraybackslash\bfseries}p{.18\linewidth}>{\raggedright\arraybackslash}p{.35\linewidth}>{\raggedright\arraybackslash}X@{}}
\toprule
\textbf{Assignment} & \textbf{Supplied Upstream Checkpoint} & \textbf{Evaluated Downstream Operations} \\
\midrule
Joist hanger & Parametric hanger body, slot geometry, and persistent dimensional spreadsheet. & Temporary hanging tabs, tool-clearance cutouts, permanent fastener retention, and service access. \\
\addlinespace[4pt]
Manifold block & Parametric manifold block, port interfaces, and separated internal gallery networks. & Plugs, sealing interfaces, port fittings, service hardware, and secondary operating configuration. \\
\addlinespace[4pt]
Dwelling layout & Structural shell, partitioned room layout, acoustic bedroom zoning, and target room areas. & Door swings, accessible circulation routes, room furnishing, kitchen/bath fixtures, fenestration, and plans. \\
\addlinespace[4pt]
Modular bridge & Bank topography, positioned main deck and side-truss span, and modular component library. & Bearing supports, bank approaches, guardrails, thermal/movement joints, and engineering drawings. \\
\addlinespace[4pt]
Fleet service depot & Site boundary, bus parking and charger bays, and primary maintenance-shed structure. & Swept-path circulation, wash bay and parts storage, maintenance clearances, utility routing, and site plans. \\
\bottomrule
\end{tabularx}
\end{table}

\paragraph{Upstream Checkpoints and Downstream Scoring.} For each assignment in this subset, we partition the workflow $\mathcal{W}_t(\delta_t)$ at a predeclared stage boundary separating initial structural setup from downstream mechanism integration, spatial outfit, and deliverable export (Table~\ref{tab:supp-stage-boundaries}). In the \emph{Continuation} setting, the agent starts from a validated intermediate \texttt{.FCStd} checkpoint generated by GPT-6 Astra that satisfies the upstream setup. Crucially, both \emph{Baseline} (full workflow from scratch) and \emph{Continuation} are graded strictly on the identical set of downstream checklist items, so pre-supplied upstream geometry confers zero direct score credit. The observed continuation gains ($+1.53$ on GPT-6.1 Sol and $+8.48$ on Qwen3.8-Max) therefore isolate the benefit of preventing early datum and dimensional drift from compounding into later stages.

\paragraph{CadQuery-Only and GUI-Only Interfaces.} On the same 20 assignments and downstream checklist items, we compare our unified native FreeCAD MCP + Python interface against two alternative paradigms: (i) \emph{CadQuery-only}, where agents author standalone CadQuery scripts and import static BREP solids without native FreeCAD parametric features or document hierarchy control, and (ii) \emph{GUI-only}, where agents operate FreeCAD purely via screen-space mouse/keyboard actions and viewport screenshots without Python or MCP APIs. CadQuery-only forfeits substantial credit on parametric editability, named assembly hierarchies, and native project conventions ($-16.61$ on Sol, $-8.56$ on Qwen3.8-Max), while GUI-only suffers severe precision and horizon bottlenecks ($-25.43$ on Sol, $-14.19$ on Qwen3.8-Max).

\clearpage
\section{Qualitative Examples and Gallery}
\label{app:example}

\subsection{Representative Assignments: Instructions, Context, and Deliverables}
\label{app:task-examples}

Figure~\ref{fig:supp-task-examples} illustrates two representative \benchname{} commissions alongside their multimodal supporting context and submitted native assemblies. In (a), a quick-change probe-guide assignment anchors new mechanism design to an existing 2D engineering drawing. In (b), an architectural assignment requires assembling and furnishing a three-bedroom apartment from a library of native FreeCAD wall, floor, and fixture components while satisfying room-area, circulation, and egress constraints.

\begin{center}
\begin{minipage}{\textwidth}
\centering
\includegraphics[width=\textwidth]{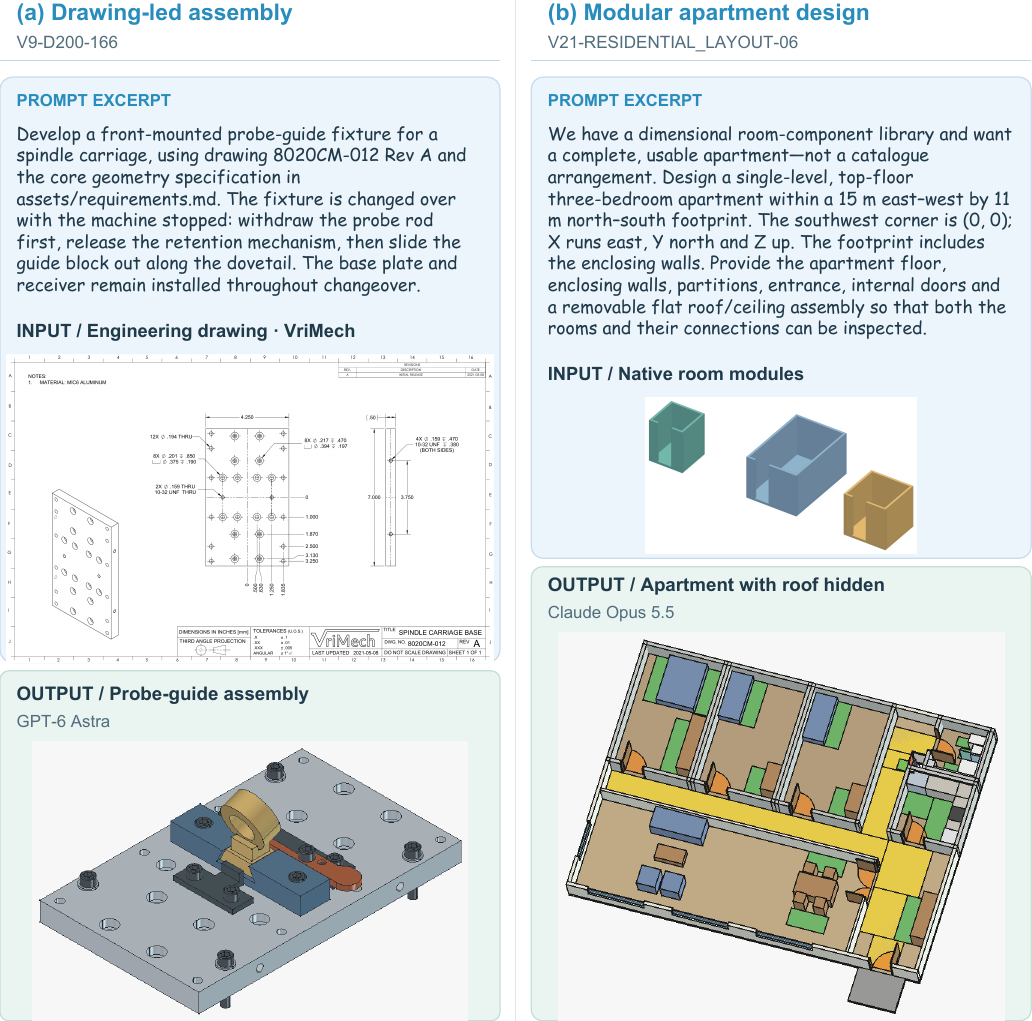}
\captionof{figure}{\textbf{Representative \benchname{} assignments, multimodal context, and submitted deliverables.} (a) A VriMech base-plate engineering drawing anchors a quick-change probe-guide assembly in Mechanical \& Product Design. (b) Supplied native FreeCAD architectural components are assembled into a furnished three-bedroom apartment; the roof is hidden to reveal the interior layout and circulation.}
\label{fig:supp-task-examples}
\end{minipage}
\end{center}

\clearpage
\subsection{End-to-End Trajectory and Independent Native Evaluation}
\label{app:example-workflow}

Figure~\ref{fig:supp-example-workflow} traces a complete belt-drive retrofit workflow (assignment \texttt{V23-A04}) from agentic authoring to independent native inspection. During generation, GPT-6 Astra inspects the supplied pedestal geometry, constructs an adjustable belt transmission and protective guard, visually verifies orthographic drawing sheets, and exports the required handoff package. During evaluation, an isolated judge agent reopens the submitted \texttt{.FCStd} assembly, duplicates working copies to test extreme shaft-center adjustment states, and verifies a minimum $6\,\mathrm{mm}$ guard clearance with zero solid interference before recording item-level verdicts.

\begin{center}
\begin{minipage}{\textwidth}
\centering
\includegraphics[width=\textwidth]{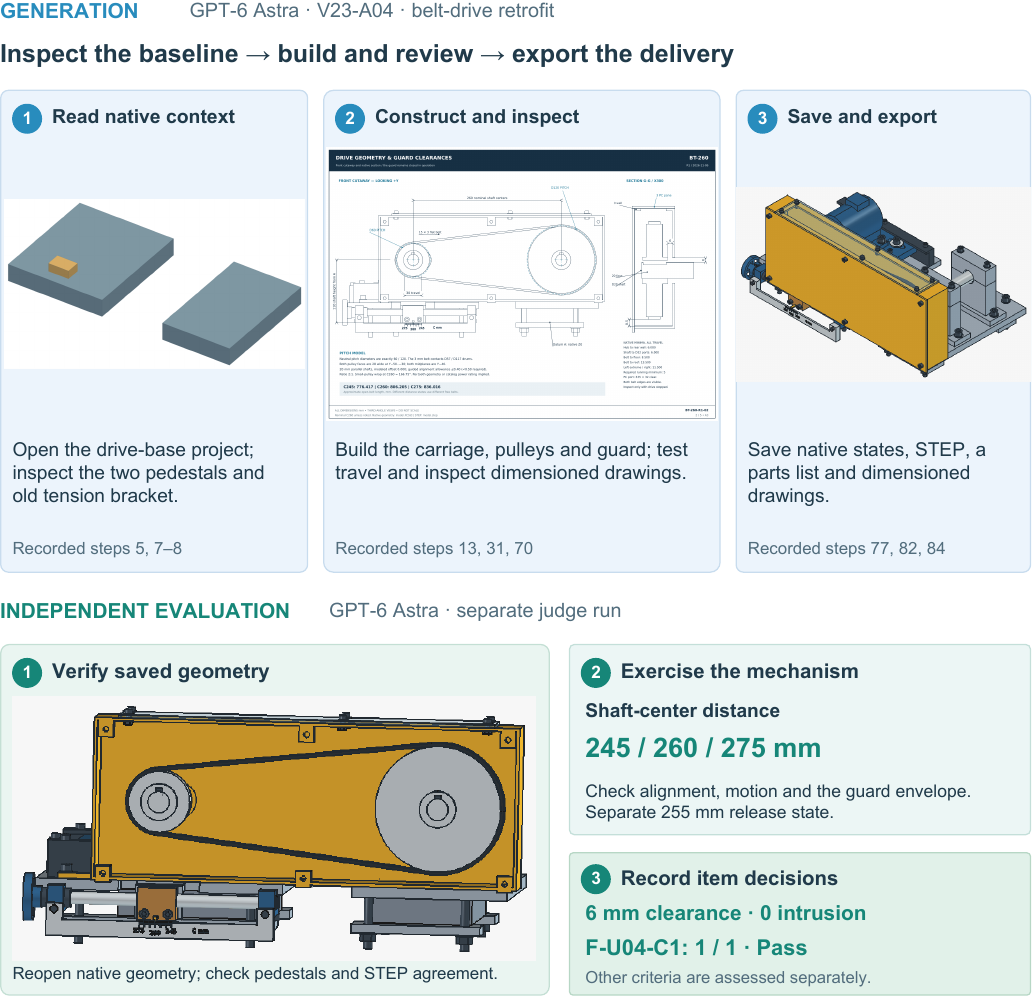}
\captionof{figure}{\textbf{End-to-end authoring trajectory and independent native evaluation on a belt-drive retrofit (\texttt{V23-A04}).} Top: key authoring steps by GPT-6 Astra, progressing from context inspection and parametric transmission modeling to TechDraw sheet verification (step~70) and deliverable export. Bottom: isolated judge verification across extreme shaft-center travel states, confirming a $6\,\mathrm{mm}$ minimum guard clearance and zero solid intrusion on native working copies.}
\label{fig:supp-example-workflow}
\end{minipage}
\end{center}

\clearpage
\subsection{Failure Case Analysis: Obstructed Drainage Outlet}
\label{app:example-failure}

Figure~\ref{fig:supp-drainage-failure} highlights why native geometric inspection is indispensable beyond surface-level visual rendering. On civil assignment \texttt{V23-C02}, GPT-6.1 Sol constructs a visually coherent retaining terrace complete with a drainage pipe and outlet apron, yet boolean placement of the lower-ground terrain solid inadvertently buries the discharge channel. While exterior overview renders appear plausible, toggling solid visibility and executing native point-in-solid probes $1\,\mathrm{mm}$ above the channel invert confirm that soil obstructs the entire outlet path, triggering a critical functional failure.

\begin{center}
\begin{minipage}{\textwidth}
\centering
\includegraphics[width=\textwidth,height=0.72\textheight,keepaspectratio]{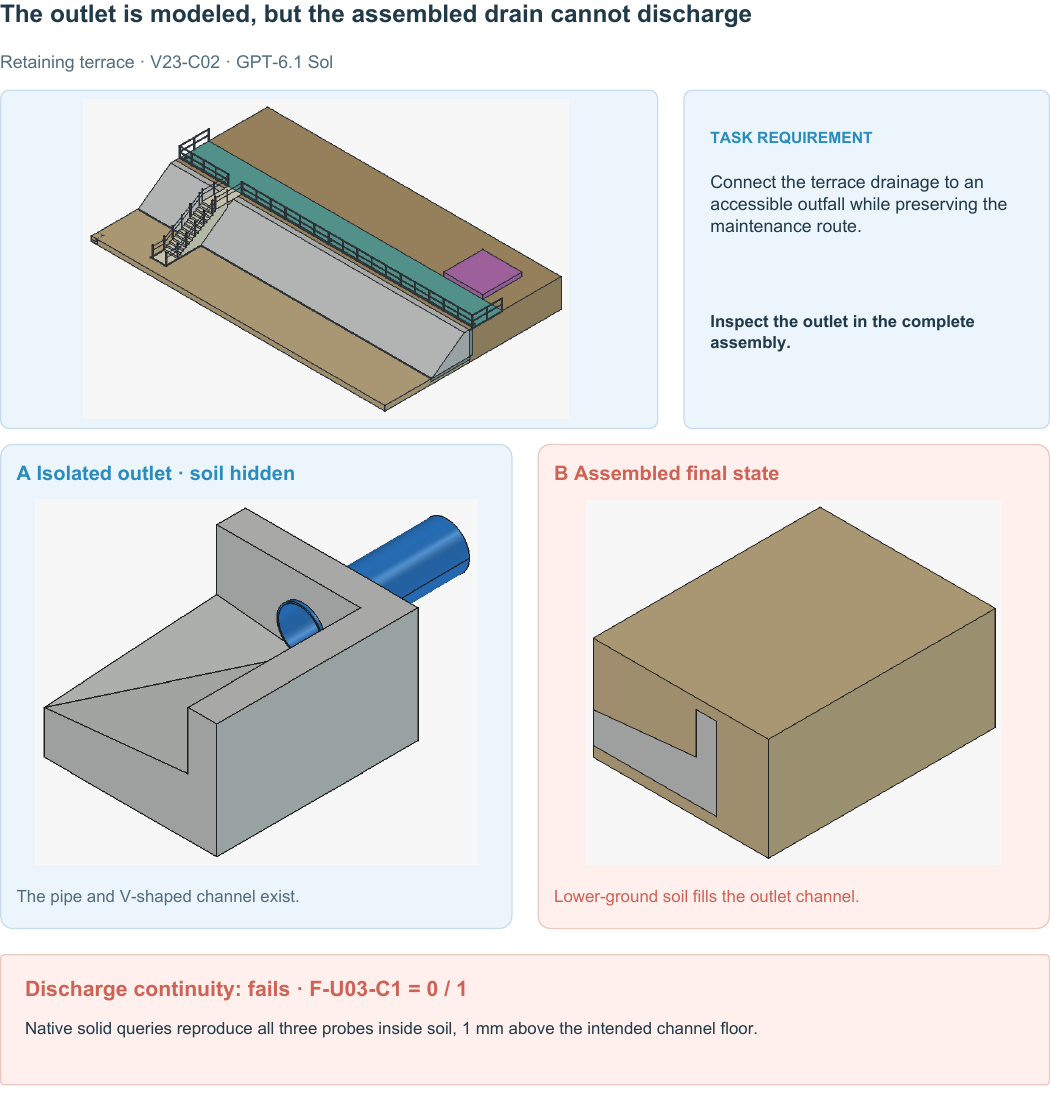}
\captionof{figure}{\textbf{Hidden functional failure exposed by native solid inspection (\texttt{V23-C02}).} Top: submitted retaining-terrace and access-ramp assembly by GPT-6.1 Sol. Bottom: close-up inspection of the drainage outlet with the terrain solid hidden (left) versus restored (right). Three native point-in-solid probes $1\,\mathrm{mm}$ above the channel invert fall inside the terrain volume, catching a buried-outlet defect that looks plausible in exterior overview renders.}
\label{fig:supp-drainage-failure}
\end{minipage}
\end{center}

\clearpage
\subsection{Cross-Domain Deliverable Gallery}
\label{app:gallery}

Figure~\ref{fig:supp-gallery-mechanical} showcases representative deliverables spanning mechanical assemblies, architectural layouts, electrical designs, and engineering systems. Together, these examples illustrate the broad coverage of \benchname{} across design domains and artifact types, extending beyond isolated part modeling to integrated engineering workflows.

\begin{center}
\begin{minipage}{\textwidth}
\centering
\includegraphics[width=\textwidth]{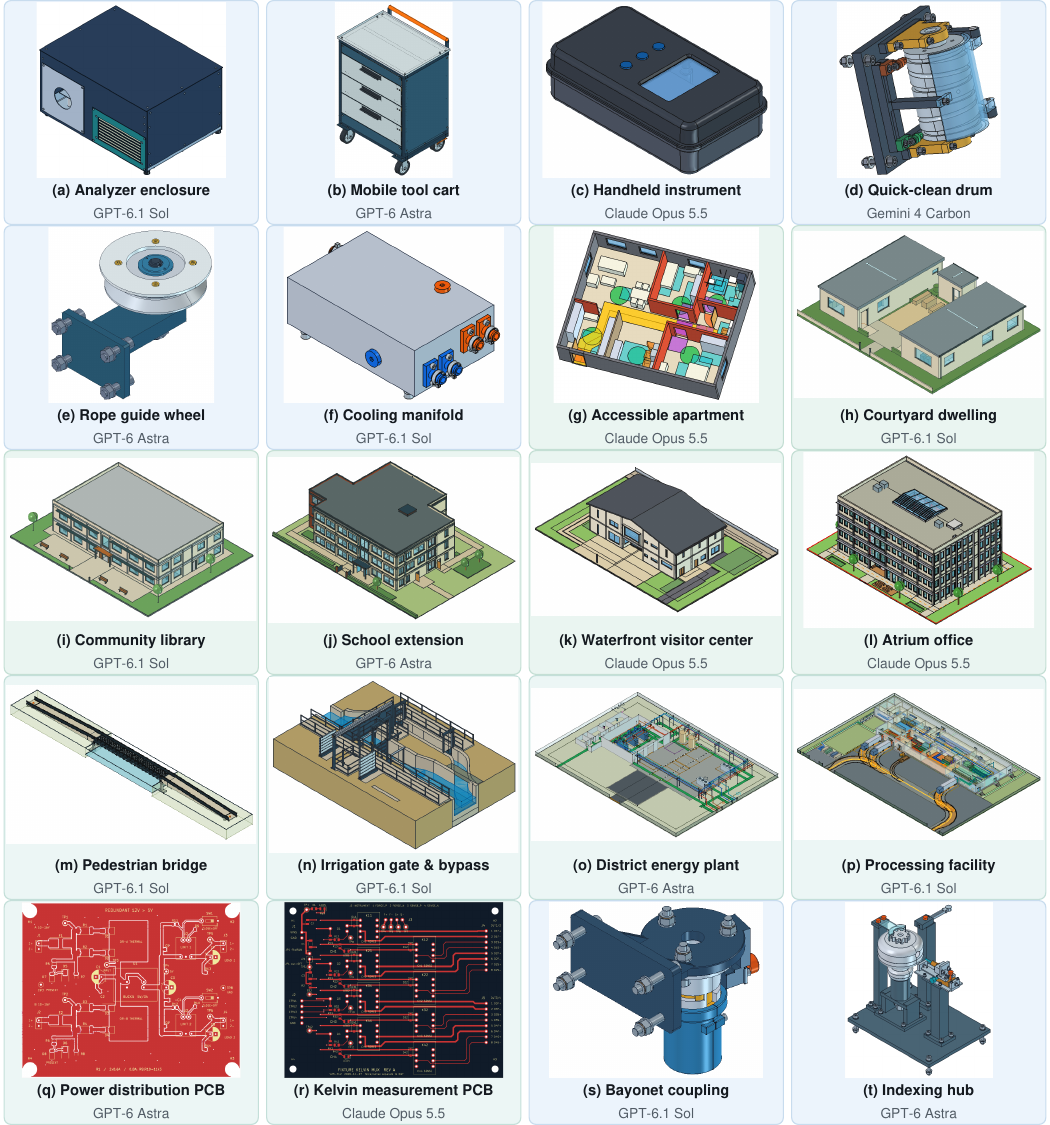}
\captionof{figure}{\textbf{Gallery of native deliverables generated across all five \benchname{} domains.} Representative submissions spanning (a--f) Mechanical \& Product Design, (g--l) Architecture \& Interiors, (m--r) Civil Infrastructure, Plant \& Facility Layout, and Circuits \& PCB Design, and (s--t) industrial hardware components, labeled with the generating model beneath each artifact.}
\label{fig:supp-gallery-mechanical}
\label{fig:supp-gallery-architecture}
\label{fig:supp-gallery-systems}
\end{minipage}
\end{center}

\end{document}